\documentclass[lettersize,journal]{IEEEtran}
\usepackage{amsmath}
\usepackage[T1]{fontenc}
\usepackage{newtxtext}
\usepackage{newtxmath}
\usepackage{bm}
\usepackage{booktabs}
\usepackage{multirow}
\usepackage{graphicx}
\usepackage{xcolor}
\usepackage{colortbl}
\definecolor{maincol}{gray}{0.9}
\usepackage{tikz}
\usetikzlibrary{arrows.meta,positioning,fit,calc,shapes.geometric,backgrounds}
\usepackage{xurl}
\usepackage{siunitx}
\usepackage{cite}
\usepackage[hidelinks]{hyperref}
\hypersetup{pdfauthor={Ke Guo, Chen Lv},pdftitle={Agent-Centric Flow Matching and Future-Replacement Credit Assignment for Realistic Traffic Simulation},pdfsubject={Preprint},pdfkeywords={Credit assignment, flow matching, generative models, multi-agent reinforcement learning, traffic simulation}}

\expandafter\newcommand\csname trafficicon@car_blue\endcsname[1]{\includegraphics[#1]{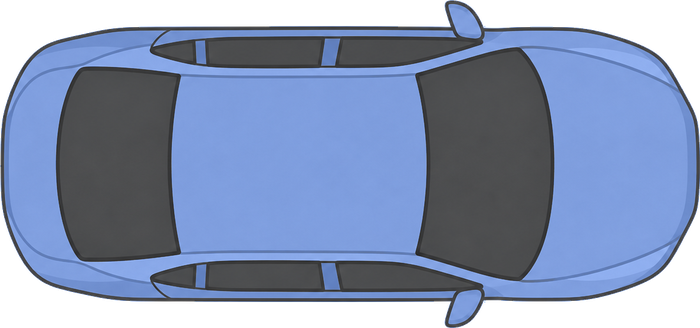}}
\expandafter\newcommand\csname trafficicon@car_grey\endcsname[1]{\includegraphics[#1]{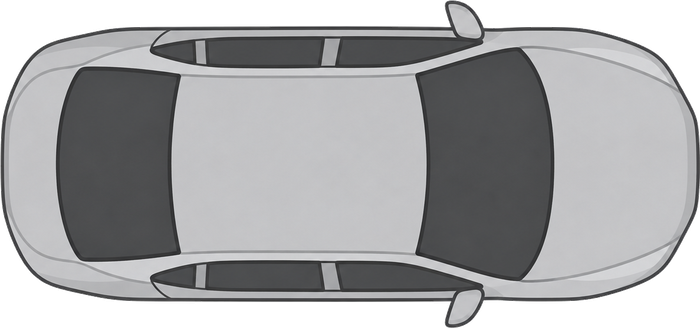}}
\expandafter\newcommand\csname trafficicon@car_noise\endcsname[1]{\includegraphics[#1]{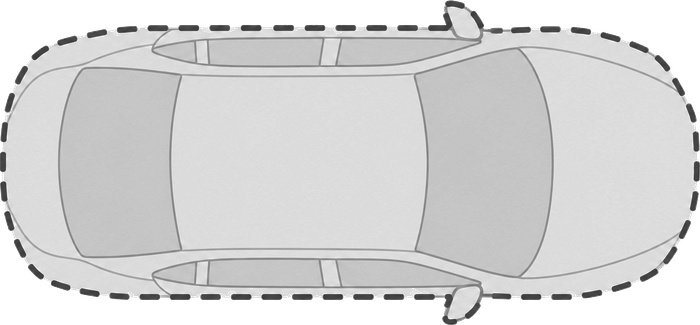}}
\expandafter\newcommand\csname trafficicon@car_orange\endcsname[1]{\includegraphics[#1]{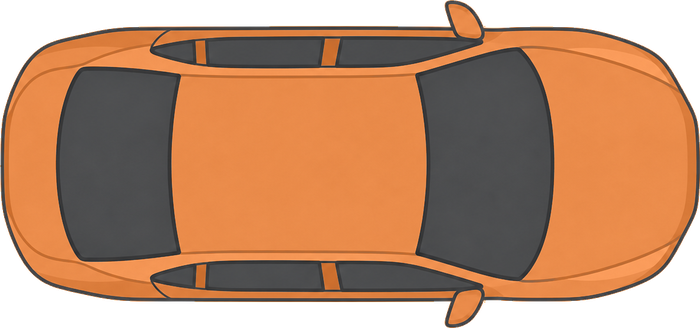}}
\expandafter\newcommand\csname trafficicon@car_red\endcsname[1]{\includegraphics[#1]{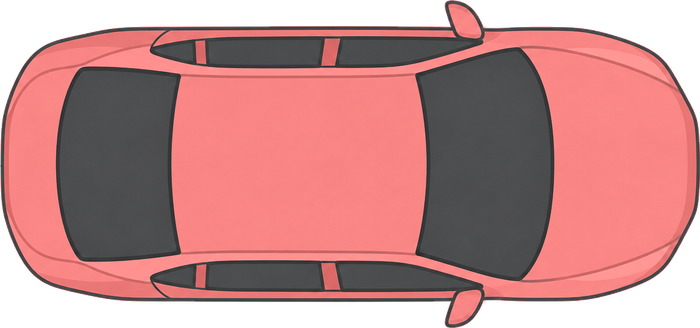}}
\expandafter\newcommand\csname trafficicon@truck_grey\endcsname[1]{\includegraphics[#1]{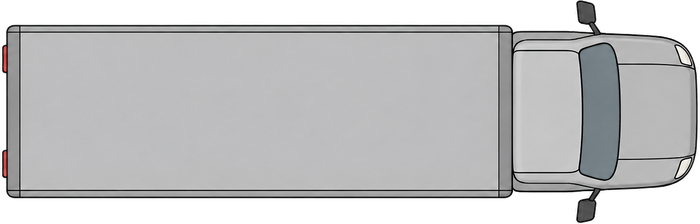}}
\expandafter\newcommand\csname trafficicon@pedestrian\endcsname[1]{\includegraphics[#1]{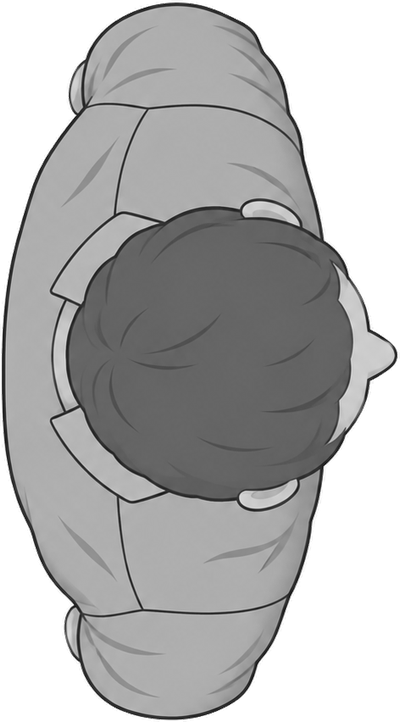}}
\expandafter\newcommand\csname trafficicon@pedestrian_red\endcsname[1]{\includegraphics[#1]{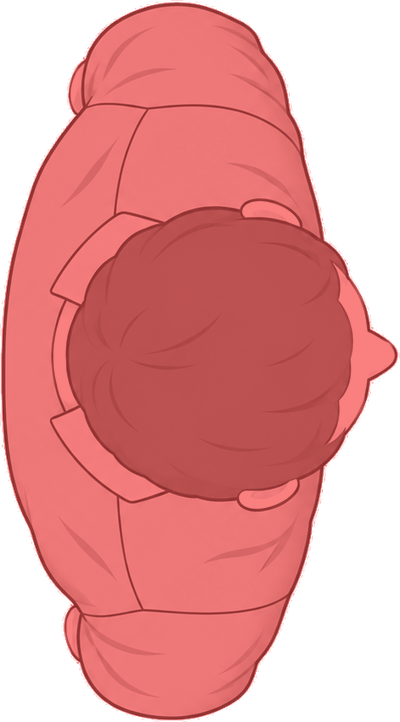}}

\newcommand{\E}{\mathbb{E}}
\newcommand{\hd}[1]{\begin{tabular}[b]{@{}c@{}}#1\end{tabular}}

\begin{document}
\bstctlcite{IEEEexample:BSTcontrol}

\title{Agent-Centric Flow Matching and\\ Future-Replacement Credit Assignment\\ for Realistic Traffic Simulation}
\author{Ke Guo and Chen Lv%
\thanks{Ke Guo and Chen Lv are with the School of Mechanical and Aerospace Engineering, Nanyang Technological University, Singapore 639798.}%
\thanks{This work has been submitted to the IEEE for possible publication. Copyright may be transferred without notice, after which this version may no longer be accessible.}}

\markboth{Preprint}{}

\maketitle

\begin{abstract}
Generating and simulating interacting agents raises two learning problems: modeling relative geometry in a joint generative model and assigning credit to individual actions under a nonlinear realism reward computed across agents and rollouts. We study both problems in traffic simulation. We propose Agent-Centric Flow (ACF), a flow-matching scene initializer whose denoiser represents nearby agents and map elements in each agent's current noisy frame. It predicts local pose corrections and jointly updates the physical states, enabling collision guidance. For policy optimization, we propose future-replacement (FR) credit, which replaces the acting agent's future statistics with their mean over the other rollouts, keeps the past and other agents' statistics fixed, and recomputes the reward. FR provides action-wise credit without a critic or additional rollouts. On Waymo, ACF outperforms state-of-the-art scene initializers on nearly all initial-scene metrics and all closed-loop metrics. On the Waymo Sim Agents benchmark, our policy achieves a state-of-the-art realism meta-metric of 0.7890. With further fine-tuning on ACF-generated scenes, our simulator achieves a realism score of 0.6546 on the Scenario Generation benchmark, the highest among state-of-the-art closed-loop methods.
\end{abstract}


\section{Introduction}
\label{sec:intro}

Generating and simulating interacting agents raises two learning problems. First, a joint generative model must represent the geometry of agents relative to one another and to their surroundings. Second, when the reward is a nonlinear function of the statistics of many agents and rollouts, credit must be assigned to individual actions. We study both problems in traffic simulation, which supports autonomous-vehicle testing at scales and in situations that are difficult to reproduce on the road~\cite{dosovitskiy2017carla,gulino2023waymax,chen2024e2e}. Its realism depends on both the initial spatial configuration and subsequent interactions. During a lane change, for example, the initial positions determine the gap in the target lane, and the following driver's response determines whether it remains. The first problem thus arises in scene initialization~\cite{tan2021scenegen,rowe2025scenariodreamer} and the second in closed-loop behavior simulation~\cite{wu2024smart,zhang2025catk}.

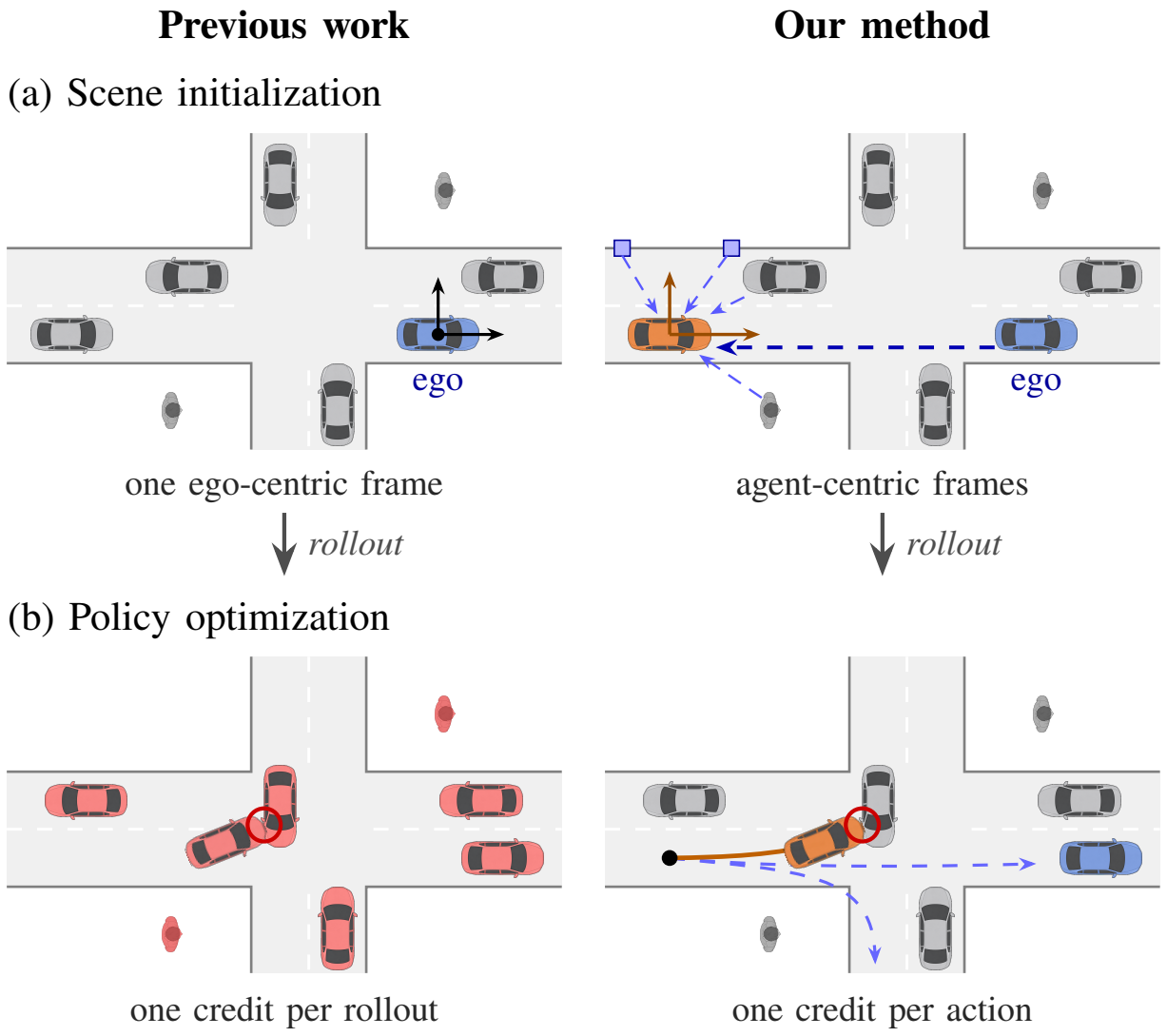
\begin{figure}[t]
\centering
\begin{tikzpicture}[
  font=\scriptsize, >=Stealth,
  rel/.style={blue!65, densely dashed, line width=0.45pt, -{Stealth[length=1.1mm]}},
  capt/.style={font=\scriptsize, align=center, text=black!85, inner sep=0pt},
  hdr/.style={font=\footnotesize, align=center}
]
\def\pw{38.6mm}\def\ph{27mm}
\newcommand{\car}[5][]{\node[inner sep=0pt, rotate=#5, #1] (#3) at (#4) {\csname trafficicon@car_#2\endcsname{width=5.7mm}};}
\newcommand{\ped}[2]{\node[inner sep=0pt] at (#1) {\csname trafficicon@pedestrian#2\endcsname{height=2.5mm}};}
\node[hdr, anchor=base] at (0.5*\pw, 5.6mm) {\textbf{Previous work}};
\node[hdr, anchor=base] at (1.5*\pw+3mm, 5.6mm) {\textbf{Our method}};

\newcommand{\crossroad}{
  \fill[black!6] (0,-9mm) rectangle (\pw,-17mm);
  \fill[black!6] (17mm,-1mm) rectangle (25mm,-23mm);
  \draw[black!50, line width=0.5pt] (0,-9mm) -- (17mm,-9mm) -- (17mm,-1mm);
  \draw[black!50, line width=0.5pt] (25mm,-1mm) -- (25mm,-9mm) -- (\pw,-9mm);
  \draw[black!50, line width=0.5pt] (0,-17mm) -- (17mm,-17mm) -- (17mm,-23mm);
  \draw[black!50, line width=0.5pt] (25mm,-23mm) -- (25mm,-17mm) -- (\pw,-17mm);
  \draw[white, dashed, line width=0.55pt] (0,-13mm) -- (16.5mm,-13mm) (25.5mm,-13mm) -- (\pw,-13mm);
  \draw[white, dashed, line width=0.55pt] (21mm,-1mm) -- (21mm,-8.5mm) (21mm,-17.5mm) -- (21mm,-23mm);
}
\newcommand{\initagents}[1]{
  \car{#1}{F}{4.5mm,-15mm}{0}
  \car{grey}{A}{12.5mm,-11mm}{180}
  \car{grey}{B}{19mm,-4.6mm}{-90}
  \car{grey}{D}{34.5mm,-11mm}{180}
  \car{blue}{S}{30mm,-15mm}{0}
  \car{grey}{C}{23mm,-19.9mm}{90}
  \ped{30.5mm,-5mm}{}
  \ped{11.5mm,-20.3mm}{}
}
\begin{scope}
  \crossroad
  \initagents{grey}
  \coordinate (O) at (30mm,-15mm);
  \draw[-{Stealth[length=1.2mm]}, black, line width=0.6pt] (O) -- ++(4.6mm,0);
  \draw[-{Stealth[length=1.2mm]}, black, line width=0.6pt] (O) -- ++(0,4mm);
  \fill[black] (O) circle (0.45mm);
  \node[font=\scriptsize, text=blue!60!black, anchor=north, inner sep=0.5pt] at (30mm,-17.5mm) {ego};
  \node[capt, anchor=north] at (0.5*\pw,-24.4mm) {one ego-centric frame};
\end{scope}
\begin{scope}[xshift=\pw+3mm]
  \crossroad
  \foreach \p in {(1.2mm,-9mm),(8.8mm,-9mm)} \node[rectangle, fill=blue!30, draw=blue!60!black, line width=0.3pt, minimum size=1.1mm, inner sep=0pt] at \p {};
  \initagents{orange}
  \foreach \p in {(A),(10.9mm,-19.4mm),(1.2mm,-9.5mm),(8.5mm,-9.5mm)} \draw[rel] \p -- (F);
  \draw[blue!70!black, dashed, line width=0.75pt, -{Stealth[length=1.5mm]}] (27.1mm,-15.9mm) -- (7.7mm,-15.9mm);
  \draw[-{Stealth[length=1.2mm]}, orange!60!black, line width=0.65pt] (4.5mm,-15mm) -- ++(6.3mm,0);
  \draw[-{Stealth[length=1.2mm]}, orange!60!black, line width=0.65pt] (4.5mm,-15mm) -- ++(0,4.4mm);
  \node[font=\scriptsize, text=blue!60!black, anchor=north, inner sep=0.5pt] at (30mm,-17.5mm) {ego};
  \node[capt, anchor=north] at (0.5*\pw,-24.4mm) {agent-centric frames};
\end{scope}
\foreach \c in {0.5*\pw, 1.5*\pw+3mm} {
  \draw[->, line width=0.8pt, black!70] (\c,-27.4mm) -- (\c,-31.8mm);
  \node[font=\scriptsize\itshape, text=black!70, anchor=west, inner sep=4.5pt] at (\c,-29.5mm) {rollout};
}
\node[hdr, anchor=base west, inner sep=0pt] at (0,0.9mm) {(a) Scene initialization};
\node[hdr, anchor=base west, inner sep=0pt] at (0,-35.5mm) {(b) Policy optimization};

\newcommand{\trainagents}[4]{
  \car{#2}{c2}{19mm,-11.4mm}{-90}
  \car{#1}{c1}{15.3mm,-13.9mm}{22}
  \car{#2}{c3}{5.5mm,-11mm}{180}
  \car{#2}{c4}{33mm,-11mm}{180}
  \car{#4}{c5}{34.5mm,-15mm}{0}
  \car{#2}{c6}{23mm,-19.9mm}{90}
  \ped{30.5mm,-5mm}{#3}
  \ped{11.5mm,-20.3mm}{#3}
  \draw[red!80!black, line width=0.8pt] (17.9mm,-12.7mm) circle (1.15mm);
}
\begin{scope}[yshift=-36.4mm]
  \crossroad
  \trainagents{red}{red}{_red}{red}
  \node[capt, anchor=north] at (0.5*\pw,-24.6mm) {one credit per rollout};
\end{scope}
\begin{scope}[xshift=\pw+3mm, yshift=-36.4mm]
  \crossroad
  \draw[blue!60, dashed, line width=0.6pt, -{Stealth[length=1.2mm]}] (4.5mm,-15mm) .. controls (11mm,-15.6mm) and (19mm,-15.7mm) .. (30mm,-15.4mm);
  \draw[blue!60, dashed, line width=0.6pt, -{Stealth[length=1.2mm]}] (4.5mm,-15mm) .. controls (13.5mm,-15.9mm) and (18.6mm,-16mm) .. (18.8mm,-22.4mm);
  \draw[orange!75!black, line width=0.9pt] (4.5mm,-15mm) .. controls (8.5mm,-14.95mm) and (12mm,-14.8mm) .. (15.3mm,-13.9mm);
  \trainagents{orange}{grey}{}{blue}
  \fill[black] (4.5mm,-15mm) circle (0.55mm);
  \node[capt, anchor=north] at (0.5*\pw,-24.6mm) {one credit per action};
\end{scope}
\end{tikzpicture}
\caption{\textbf{Scene initialization and policy optimization.} (a) Previous scene initializers~\cite{rowe2025scenariodreamer,jiang2026vectorworld,lee2025pathdiffuser} take and predict all poses in the frame of the ego vehicle (blue, black axes). ACF uses each agent's own frame (orange axes). Dashed arrows show its inputs from nearby agents, map tokens (squares) and the ego vehicle. (b) The rollout from (a) leads to a collision (circle). Previous RL methods~\cite{pei2026smartr1,ahmadi2026rlftsim} give all actions of a rollout the same credit (red). To credit one action (dot), FR replaces the feature statistics of the vehicle's future (orange path) with their mean over the other rollouts (dashed blue curves) and recomputes the reward. The credit of this action is the pool reward minus the reward after replacement, and the other agents (gray) receive their own credits.}
\label{fig:teaser}
\end{figure}

\begin{figure*}[t]
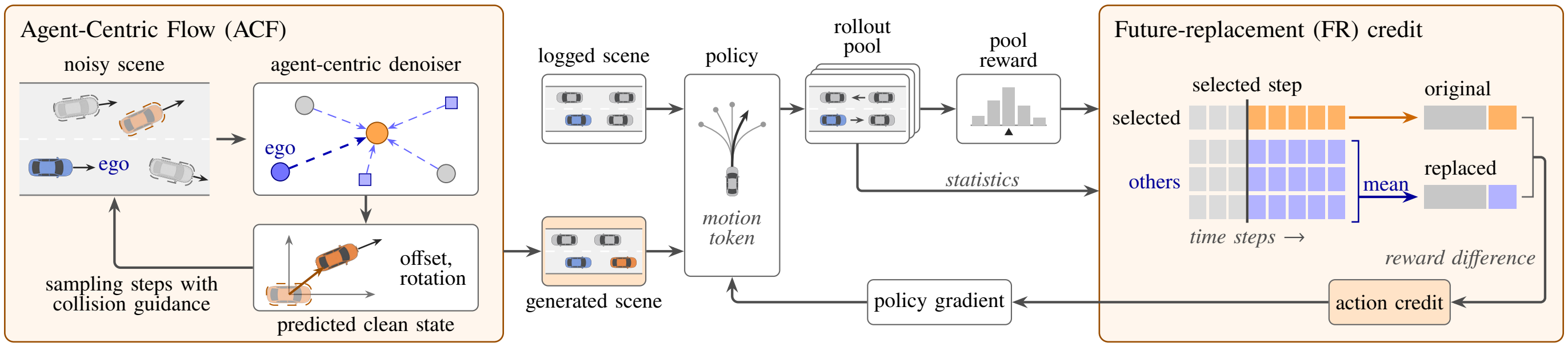

\centering
\begin{tikzpicture}[x=1mm, y=1mm,
  font=\scriptsize,
  nbox/.style={draw=black!60, rounded corners=2pt, fill=#1, inner sep=0pt, minimum width=12mm, minimum height=8mm},
  nbox/.default={white},
  box/.style={draw=black!60, rounded corners=2pt, fill=#1, align=center, inner sep=2pt},
  box/.default={white},
  blk/.style={draw=orange!60!black, line width=0.5pt, rounded corners=3pt, fill=orange!7},
  hdr/.style={font=\footnotesize, anchor=north west, inner sep=0pt},
  arr/.style={-{Stealth[length=1.8mm]}, thick, black!70},
  lab/.style={font=\scriptsize\itshape, text=black!70, align=center},
  nlab/.style={font=\scriptsize, inner sep=0pt, align=center, anchor=south},
  rel/.style={blue!60, densely dashed, line width=0.4pt, -{Stealth[length=1.1mm]}},
  gn/.style={circle, draw=black!60, fill=black!18, line width=0.35pt, inner sep=0pt, minimum size=2.1mm},
  gm/.style={rectangle, draw=blue!60!black, fill=blue!30, line width=0.3pt, inner sep=0pt, minimum size=1.35mm}
]
\newcommand{\mcar}[4][]{\node[inner sep=0pt, rotate=#4, #1] at (#3) {\csname trafficicon@car_#2\endcsname{width=3mm}};}
\newcommand{\miniroad}[1]{%
  \begin{scope}[shift={(#1)}]
    \fill[black!6] (-5.6,-2.6) rectangle (5.6,2.6);
    \draw[black!50, line width=0.4pt] (-5.6,2.6)--(5.6,2.6) (-5.6,-2.6)--(5.6,-2.6);
    \draw[white, dashed, line width=0.5pt] (-5.6,0)--(5.6,0);
  \end{scope}}
\newcommand{\ncar}[3]{%
  \node[draw=#3, dashed, line width=0.4pt, rounded corners=0.9mm, minimum width=5.2mm, minimum height=2.5mm, inner sep=0pt, rotate=#2] at (#1) {};}

\draw[blk] (0.3,0) rectangle (58,-39);
\node[hdr] at (2,-1.7) {Agent-Centric Flow (ACF)};
\node[nlab] at (13,-8.2) {noisy scene};
\fill[black!6] (2,-9) rectangle (24,-22);
\draw[black!50, line width=0.5pt] (2,-9) -- (24,-9) (2,-22) -- (24,-22);
\draw[white, dashed, line width=0.55pt] (2,-15.5) -- (24,-15.5);
\node[inner sep=0pt] at (5.6,-18.8) {\includegraphics[width=5mm]{figs/elements/car_blue.png}};
\node[inner sep=0pt, rotate=8] at (8.6,-11.9) {\includegraphics[width=5mm]{figs/elements/car_noise.png}}; \ncar{8.6,-11.9}{8}{black!55}
\node[inner sep=0pt, rotate=-14] at (19.6,-19.2) {\includegraphics[width=5mm]{figs/elements/car_noise.png}}; \ncar{19.6,-19.2}{-14}{black!55}
\node[inner sep=0pt, rotate=24, opacity=0.5] at (16.2,-13.2) {\includegraphics[width=5mm]{figs/elements/car_orange.png}}; \ncar{16.2,-13.2}{24}{orange!70!black}
\node[font=\scriptsize, text=blue!60!black, anchor=west, inner sep=0.6pt] at (10.9,-18.8) {ego};
\foreach \x/\y/\a/\l in {5.6/-18.8/0/2.6, 8.6/-11.9/8/2.2, 19.6/-19.2/-14/1.8, 16.2/-13.2/24/2.8} {
  \draw[black!85, line width=0.5pt, -{Stealth[length=1.1mm]}] ($(\x,\y)+(\a:2.6)$) -- ++(\a:\l); }
\draw[arr] (24.8,-15.5) -- (28.3,-15.5);
\node[nlab] at (42.1,-8.2) {agent-centric denoiser};
\node[box, minimum width=26mm, minimum height=13mm] (den) at (42.1,-15.5) {};
\node[gn, fill=blue!55, draw=blue!50!black] (ge) at (32.2,-19.3) {};
\node[gn] (g1) at (35,-11.6) {};
\node[gn] (g2) at (51.4,-19.5) {};
\node[gm] (m1) at (42,-20.2) {};
\node[gm] (m2) at (52,-11.3) {};
\node[gn, fill=orange!70, draw=orange!60!black, minimum size=2.5mm] (gi) at (43.4,-14.8) {};
\draw[rel] (g1) -- (gi); \draw[rel] (g2) -- (gi); \draw[rel] (m1) -- (gi); \draw[rel] (m2) -- (gi);
\draw[blue!70!black, dashed, line width=0.7pt, -{Stealth[length=1.4mm]}] (ge) -- (gi);
\node[font=\scriptsize, text=blue!60!black, anchor=south, inner sep=1pt] at (32.2,-18.2) {ego};
\node[box, minimum width=26mm, minimum height=10mm] (pred) at (42.1,-30.4) {};
\draw[arr] (den.south) -- (pred.north);
\begin{scope}[shift={(33.2,-33.5)}]
  \draw[-{Stealth[length=1.2mm]}, black!55, line width=0.4pt] (0,0) -- (10,0);
  \draw[-{Stealth[length=1.2mm]}, black!55, line width=0.4pt] (0,0) -- (0,6.9);
  \node[inner sep=0pt, opacity=0.5] at (0,0) {\includegraphics[width=5mm]{figs/elements/car_orange.png}};
  \ncar{0,0}{0}{orange!70!black}
  \node[inner sep=0pt, rotate=22] at (5.6,4.3) {\includegraphics[width=5mm]{figs/elements/car_orange.png}};
  \draw[-{Stealth[length=1.3mm]}, orange!60!black, line width=0.75pt] (0,0) -- (4.1,3.2);
  \node[font=\scriptsize, anchor=west, align=left, inner sep=0pt] at (12.8,3.1) {offset,\\[-1.5pt]rotation};
  \draw[black!85, line width=0.5pt, -{Stealth[length=1.1mm]}] ($(5.6,4.3)+(22:2.6)$) -- ++(22:3);
\end{scope}
\draw[arr, rounded corners=2pt] (pred.west) -- (13,-30.4) -- (13,-22.2);
\node[font=\scriptsize, anchor=north, align=center, inner sep=1.5pt] at (15,-30.8) {sampling steps with\\[-1.5pt]collision guidance};
\node[font=\scriptsize, anchor=north, inner sep=0pt] at (42.1,-36) {predicted clean state};

\node[nbox] (log) at (68.5,-12) {};
\miniroad{68.5,-12}
\mcar{grey}{65.7,-10.7}{180} \mcar{grey}{71.8,-10.7}{180} \mcar{blue}{66.7,-13.3}{0} \mcar{grey}{71.5,-13.3}{0}
\node[nlab] at (68.5,-7.2) {logged scene};
\node[nbox=orange!22] (acf) at (68.5,-28.5) {};
\miniroad{68.5,-28.5}
\mcar{grey}{65.1,-27.2}{180} \mcar{grey}{70.1,-27.2}{180} \mcar{blue}{66.7,-29.8}{0} \mcar{orange}{71.9,-29.8}{0}
\node[nlab, anchor=north] at (68.5,-33.3) {generated scene};
\draw[arr] (58,-28.5) -- (acf.west);

\node[nbox, minimum width=11mm, minimum height=23.4mm] (pol) at (84.5,-19.7) {};
\node[nlab] at (84.5,-7.2) {policy};
\begin{scope}[shift={(84.5,-20.4)}]
  \foreach \ex/\ey/\cx in {-3.6/6.6/-1.2, -1.9/8.3/-0.4, 0/8.9/0, 3.6/6.6/1.2} {
    \draw[black!40, line width=0.4pt] (0,1.7) .. controls (0,4.6) and (\cx,5.6) .. (\ex,\ey);
    \fill[black!40] (\ex,\ey) circle (0.32);
  }
  \draw[black!80, line width=0.8pt, -{Stealth[length=1.3mm]}] (0,1.7) .. controls (0,4.6) and (0.4,5.6) .. (1.9,8.3);
  \node[inner sep=0pt, rotate=90] at (0,0) {\includegraphics[width=3.4mm]{figs/elements/car_grey.png}};
\end{scope}
\node[lab, anchor=north, inner sep=0pt] at (84.5,-23.7) {motion\\[-1.5pt]token};
\draw[arr] (log.east) -- (log.east -| pol.west);
\draw[arr] (acf.east) -- (acf.east -| pol.west);

\foreach \o in {1.2,0.6} { \node[nbox] at ($(99,-12)+(\o,\o)$) {}; }
\node[nbox] (pool) at (99,-12) {};
\miniroad{99,-12}
\draw[black!70, line width=0.5pt, -{Stealth[length=1mm]}] (99.9,-10.7) -- (98.3,-10.7);
\draw[black!70, line width=0.5pt, -{Stealth[length=1mm]}] (98.2,-13.3) -- (99.8,-13.3);
\mcar{grey}{96.2,-10.7}{180} \mcar{grey}{101.8,-10.7}{180} \mcar{blue}{96.2,-13.3}{0} \mcar{grey}{101.8,-13.3}{0}
\node[nlab] at (99.6,-6.1) {rollout\\[-1.5pt]pool};
\node[nbox] (met) at (116.5,-12) {};
\begin{scope}[shift={(112.1,-13.9)}]
  \draw[black!50, line width=0.4pt] (0,0)--(8.8,0);
  \foreach \k/\h in {0/1.1, 1/2.9, 2/4.4, 3/2.3, 4/0.9} { \fill[black!24] (\k*1.76+0.2,0) rectangle ++(1.4,\h); }
  \fill[black!85] (4.42,-0.3) -- ++(-0.5,-0.85) -- ++(1,0) -- cycle;
\end{scope}
\node[nlab] at (116.5,-7.2) {pool\\[-1.5pt]reward};
\draw[arr] (pool.west -| pol.east) -- (pool.west);
\draw[arr] ($(pool.east)+(1.2,0)$) -- (met.west);

\draw[blk] (127,0) rectangle (180.7,-39);
\node[hdr] at (128.7,-1.7) {Future-replacement (FR) credit};
\draw[arr] (met.east) -- (127,-12);
\draw[arr, rounded corners=1.5pt] (99,-16) -- (99,-21.5) -- (127,-21.5);
\node[lab, anchor=south, inner sep=1pt] at (113.5,-21.4) {statistics};
\begin{scope}[shift={(137.4,-11.6)}]
  \def\cw{2.3}\def\rh{3.2}
  \foreach \g/\yo in {0/0, 1/-4, 2/-7.2, 3/-10.4} {
    \foreach \c in {0,...,7} {
      \ifnum\c<3
        \fill[black!14] (\c*\cw, \yo) rectangle ++(\cw-0.35, -\rh+0.45);
      \else
        \ifnum\g=0
          \fill[orange!60] (\c*\cw, \yo) rectangle ++(\cw-0.35, -\rh+0.45);
        \else
          \fill[blue!30] (\c*\cw, \yo) rectangle ++(\cw-0.35, -\rh+0.45);
        \fi
      \fi
    }
  }
  \draw[thick, black!75] (3*\cw-0.18, 0.7) -- (3*\cw-0.18, -13.6);
  \node[font=\scriptsize, anchor=south, inner sep=1pt] at (3*\cw-0.18, 0.7) {selected step};
  \node[font=\scriptsize, anchor=east, inner sep=0pt] at (-0.9, -1.4) {selected};
  \node[font=\scriptsize, anchor=east, inner sep=0pt, text=blue!60!black] at (-0.9, -8.8) {others};
  \node[lab, anchor=north west, inner sep=0pt] at (0, -14.3) {time steps $\rightarrow$};
  \fill[black!22] (27.2,0) rectangle (34.4,-2.75); \fill[orange!60] (34.7,0) rectangle (37.9,-2.75);
  \fill[black!22] (27.2,-9.2) rectangle (34.4,-11.95); \fill[blue!30] (34.7,-9.2) rectangle (37.9,-11.95);
  \node[font=\scriptsize, anchor=south west, inner sep=0pt] at (27.2,0.6) {original};
  \node[font=\scriptsize, anchor=south west, inner sep=0pt] at (27.2,-8.6) {replaced};
  \draw[arr, orange!80!black] (18.5,-1.4) -- (26.5,-1.4);
  \draw[blue!60!black, line width=0.5pt] (18.8,-4.1) -- (19.6,-4.1) -- (19.6,-13.5) -- (18.8,-13.5);
  \draw[arr, blue!60!black] (19.6,-10.6) -- (26.5,-10.6);
  \node[font=\scriptsize, text=blue!60!black, anchor=south, inner sep=1pt] at (22.8,-10.3) {mean};
  \draw[black!60, line width=0.5pt] (38.5,-1.4) -- (39.8,-1.4) -- (39.8,-10.6) -- (38.5,-10.6);
\end{scope}
\node[box=orange!22, minimum height=5.2mm, inner sep=2.2pt] (credit) at (160.6,-34.4) {action credit};
\draw[arr, rounded corners=1.5pt] (177.2,-17.6) -- (178.6,-17.6) -- (178.6,-34.4) -- (credit.east);
\node[lab, anchor=east, inner sep=0pt] at (177.6,-29.4) {reward difference};
\node[box, minimum height=5.2mm, inner sep=2.2pt] (pg) at (108.5,-34.4) {policy gradient};
\draw[arr] (credit.west) -- (pg.east);
\draw[arr, rounded corners=2pt] (pg.west) -| (pol.south);
\end{tikzpicture}
\caption{\textbf{Our scenario-generation simulator and the policy fine-tuning loop.} ACF generates an initial scene from the map, agent types and ego state. The policy samples a pool of rollouts from a logged or generated initial scene. The reward uses the pool's feature histograms to score the logged values (triangle). Each row in the FR block shows the same agent's statistics in one rollout. From the selected time step onward, FR replaces the statistics in orange with their mean over the other rollouts (blue). The credit is the pool reward minus the reward after replacement.}
\label{fig:overview}
\end{figure*}

For scene initialization, rule-based methods~\cite{li2022metadrive,fauth2025shred} place vehicles using hand-designed rules, which limits their realism. Autoregressive models~\cite{tan2021scenegen,feng2023trafficgen,mahjourian2024unigen} generate agents sequentially, which can accumulate errors and increase sampling time. Diffusion and flow models~\cite{ho2020ddpm,lipman2023flow} generate all agents in parallel. Latent models~\cite{pronovost2023scenariodiffusion,chitta2024sledge,rowe2025scenariodreamer,jiang2026vectorworld} compress the scene, which loses geometric information, and must decode it before geometric constraints such as collision avoidance can guide sampling. Other models~\cite{jiang2024scenediffuser,lee2025pathdiffuser} avoid both limitations by denoising physical states directly. However, all these models predict poses in the ego vehicle's frame (Fig.~\ref{fig:teaser}(a)).

The key spatial dependencies in traffic arise from relative quantities such as inter-vehicle gaps and lane alignment. When all poses are given in the ego vehicle's frame, a network must infer these quantities from small differences between large coordinates. The resulting errors can lead to vehicle overlap and lane misalignment~\cite{rowe2025scenariodreamer}. They also degrade subsequent rollouts because traffic policies act on local surroundings~\cite{zhou2023qcnet,wu2024smart}.

To learn these local relations directly, we propose Agent-Centric Flow (ACF), a flow-matching model~\cite{lipman2023flow} that runs on the physical states of a scene. For each agent, its denoiser encodes nearby agents and map elements in the agent's own current noisy frame and predicts the agent's clean pose in the same frame. An edge from the ego vehicle indicates the agent's location in the scene. Graph attention couples the agents, and the flow updates them jointly in a shared frame. Running on physical states also enables collision guidance.

Closed-loop behavior simulation is an imitation learning (IL) problem: a policy must match the distribution of its rollouts to logged trajectories. Rule-based models~\cite{treiber2000idm} use hand-designed rules. Behavior cloning (BC)~\cite{seff2023motionlm,wu2024smart} supervises individual actions rather than trajectory distributions and suffers from distribution shift in closed loop~\cite{ross2011dagger}. Closed-loop IL~\cite{zhang2025catk} reduces this shift by training on policy rollouts, but logged actions are reliable only near the log.

Reinforcement learning (RL) can also avoid this distribution shift because it optimizes a reward computed from policy rollouts. Hand-designed rewards~\cite{lu2023imitation,peng2024improving} cover selected behaviors, while adversarial rewards~\cite{ho2016gail} depend on a learned discriminator whose training can be unstable~\cite{guo2025decompgail}. Recent methods~\cite{pei2026smartr1,ahmadi2026rlftsim} reward distributional realism~\cite{montali2023wosac} by scoring logged observations under feature distributions estimated from a pool of rollouts. This nonlinear reward couples the statistics of multiple agents and rollouts. Rollout-level credit methods assign a single signal to all actions in a rollout (Fig.~\ref{fig:teaser}(b)), so a collision can penalize a distant pedestrian and even actions taken after the collision. Difference rewards~\cite{wolpert2001payoff} compare the observed reward with a counterfactual one, but evaluating counterfactual actions through \emph{resimulation} requires many rollout branches.

We propose future-replacement (FR) credit. To credit an action, FR replaces the acting agent's statistics from that time step onward with their mean over the other rollouts and recomputes the full nonlinear reward. The reward difference estimates the contribution of the agent's future. Because the replacement statistics come from the existing pool, FR needs neither additional rollouts nor a critic. Standardized credits serve as advantages in policy optimization. The gradient estimate can be biased: actions can influence other agents or past statistics, and unevaluated agents receive no credit. We analyze this bias and compare FR with resimulation.

Fig.~\ref{fig:overview} shows the simulator and policy fine-tuning loop. ACF generates an initial scene from the map, agent types and ego state. From logged or generated scenes, the policy samples rollouts whose feature distributions are scored against the log. FR assigns action-wise advantages for policy optimization. The trained policy simulates traffic from logged or ACF-generated initial scenes.

In summary, our main contributions are as follows:
\begin{itemize}
\item \emph{Agent-centric joint generation.} We propose ACF, a flow-matching model for sets of spatially interacting agents. Its local predictions are invariant to a common planar rotation and translation, while a shared flow updates all states under collision guidance.
\item \emph{Credit assignment for nonlinear distributional rewards.} We propose FR for rewards that are known functions of additive agent-wise statistics. It credits each action by replacing the acting agent's statistics from that time step onward and recomputing the reward, without additional rollouts or a critic.
\item \emph{Gradient analysis.} We derive the bias of the raw FR gradient estimate and relate FR to estimators for linear rewards and to rollout-level credits.
\item \emph{Empirical evaluation.} On Waymo validation scenes, ACF outperforms state-of-the-art scene initializers~\cite{rowe2025scenariodreamer,jiang2026vectorworld,lee2025pathdiffuser} on nearly all initial-scene metrics and all closed-loop metrics. Our SMART-based policy~\cite{wu2024smart} fine-tuned with FR achieves a state-of-the-art realism meta-metric of 0.7890 on the \emph{Sim Agents} benchmark~\cite{montali2023wosac,waymo2025simagentsleaderboard}. Under the same settings, FR also yields a larger gain than rollout-level credits. With further fine-tuning on ACF-generated scenes, our simulator achieves a realism score of 0.6546 on the \emph{Scenario Generation} benchmark~\cite{waymo2025scenariogen}, the highest among state-of-the-art closed-loop methods.
\end{itemize}

\section{Related Work}
\label{sec:related}

\subsection{Scene Initialization}
Rule-based initializers~\cite{li2022metadrive,fauth2025shred} typically place vehicles along lane centerlines, which limits realism. Autoregressive models generate agents~\cite{tan2021scenegen,feng2023trafficgen,mahjourian2024unigen} or groups of tokens~\cite{peng2025scenestreamer} one at a time, so errors can accumulate. Diffusion and flow models sample all agents in parallel. Scenario Diffusion~\cite{pronovost2023scenariodiffusion}, DriveSceneGen~\cite{sun2024drivescenegen} and SLEDGE~\cite{chitta2024sledge} diffuse rasterized scenes or their latent codes, and Scenario Dreamer~\cite{rowe2025scenariodreamer} and VectorWorld~\cite{jiang2026vectorworld} generate latent codes of lanes and agents. These models lose information in compression, and geometric guidance on physical states would require decoding during sampling. SceneDiffuser~\cite{jiang2024scenediffuser}, \mbox{SceneDiffuser++}~\cite{tan2025scenediffuserpp} and Path Diffuser~\cite{lee2025pathdiffuser} avoid both limitations by denoising physical states. However, all these models represent poses in the frame of the ego vehicle, which can lead to vehicle overlap and lane misalignment~\cite{rowe2025scenariodreamer}. Recent motion forecasting models also emphasize interaction structure, using traffic-flow priors~\cite{wang2026swift} or intention- and interaction-conditioned diffusion~\cite{liu2026cgdtrap}, but generate future trajectories, not initial scenes. Other generative models also address sets of interacting objects: equivariant flow matching~\cite{klein2023equivariant} uses the symmetries of particle systems, and DiffuScene~\cite{tang2024diffuscene} denoises the objects of indoor scenes. In contrast to the scene initializers above, ACF runs the flow on physical states and uses each agent's own frame, as in motion prediction~\cite{gao2020vectornet,zhou2022hivt,zhou2023qcnet,cui2023gorela,shi2024mtrpp}, to encode the agent's surroundings and predict its pose. It thus learns local relations directly, avoids the information loss of a latent code and keeps the physical states available for geometric guidance during sampling. HardFlow~\cite{li2026hardflow} instead enforces hard constraints by trajectory optimization.

\subsection{Closed-Loop Behavior Simulation}
\label{sec:learned_simulation}
Rule-based driver models~\cite{li2022metadrive,caesar2021nuplan} such as the intelligent driver model (IDM)~\cite{treiber2000idm} follow hand-designed rules, which limits realism. Learned policies~\cite{chen2023survey} represent the distribution of future motion with latent variables or goals~\cite{suo2021trafficsim,xu2023bits,zhang2023trafficbots}, with diffusion or flow-matching models~\cite{huang2026vbd,jiang2024scenediffuser,tan2025scenediffuserpp,zhong2023ctg,zhong2023ctgpp,jiang2023motiondiffuser,chang2024safesim,hwang2026flowerd} or with categorical distributions over motion tokens~\cite{seff2023motionlm,philion2024trajeglish,wu2024smart,zhou2024behaviorgpt,zhang2025trajtok,huang2024drivegpt}. They are trained mainly by BC or by RL.

BC trains only on logged histories and thus suffers from distribution shift in closed loop~\cite{ross2011dagger,guo2024lasil}. To reduce it, CAT-K~\cite{zhang2025catk} rolls out the policy by choosing, among its top $K$ tokens, the one that brings each agent closest to the log. At the resulting histories, it supervises the policy with the token that leads closest to the log. This supervision remains tied to the log: it provides no guidance for states far from the log and targets individual actions.

RL instead maximizes a reward. Hand-designed rewards cover only selected behaviors such as collisions, off-road driving and the distance to the logged position~\cite{suo2021trafficsim,lu2023imitation,zhang2023rtr,peng2024improving,rowe2024ctrlsim,chen2025rift,wang2026r1sim}. Adversarial IL~\cite{ho2016gail,kuefler2017gail,bhattacharyya2018psgail,igl2022symphony} learns the reward with a discriminator, but its training is unstable in multi-agent settings~\cite{guo2025decompgail}. To reward distributional realism directly, recent RL methods use measures such as the realism meta-metric (RMM) as the reward. SMART-R1~\cite{pei2026smartr1} subtracts a fixed threshold from the RMM of each rollout. RLFTSim~\cite{ahmadi2026rlftsim} leaves out each rollout in turn and subtracts the reward of the remaining pool from the mean of these rewards. Neither method distinguishes the actions within a rollout, whereas FR gives each evaluated action its own credit.

\subsection{Credit Assignment}
\label{sec:related_credit}
Difference rewards~\cite{wolpert2001payoff} credit an action by subtracting a counterfactual reward from the observed reward. With the other agents' actions fixed, the counterfactual is the reward for a default action or the mean reward over the acting agent's possible actions. Other methods learn models to assign credit~\cite{harutyunyan2019hca,mesnard2021cca} or a critic to compare action values~\cite{foerster2018coma}. When the reward is a known function of the current state and joint action, it can instead be evaluated directly for each alternative action~\cite{castellini2025drpg}. Alternatively, \emph{resimulation} generates new continuations from the same history, as in vine sampling~\cite{schulman2015trpo}, but requires additional rollouts for every evaluated action. In our setting, the reward is a nonlinear function of feature statistics pooled over rollouts~\cite{zhang2020variational,mutti2022challenging}, so it cannot be evaluated for an alternative action without the statistics that this action would produce. FR instead replaces the acting agent's future statistics with their mean over the other rollouts of the pool and keeps all other agents' statistics fixed. It thus computes each credit in closed form, without a critic or additional rollouts.

\subsection{Scenario Generation}
\label{sec:related_scenario}
In scenario generation~\cite{waymo2025scenariogen}, a method generates the initial scene and the subsequent motion of all agents given the map, the agent counts by type and the ego vehicle's state. SimFormer~\cite{wang2025simformer} generates complete trajectories agent by agent, whereas UniTSG~\cite{xu2025unitsg} denoises the motion tokens of all agents and time steps jointly. In both methods, the agents therefore do not react to one another step by step. Other methods simulate step by step. OffReg-IDM~\cite{fauth2025shred} is largely rule-based: it places on-road agents on lane centerlines and moves them along the centerlines with IDM. SceneStreamer~\cite{peng2025scenestreamer} generates traffic lights, agent states and motion as one token sequence with a single model. We instead use two learned models. ACF generates the initial scene with a flow on physical states. A closed-loop policy, fine-tuned on the generated scenes with a realism reward, then simulates the motion step by step. Both steps are fast because ACF and the policy sample all agents in parallel.

\section{Preliminaries}
\label{sec:problem}

\subsection{Problem Formulation}
\label{sec:formulation}
We study where agents start and how they move in closed loop. Unlike models that generate entire trajectories at once, a closed-loop policy selects actions at each step in response to the evolving scene. In the Waymo \emph{Scenario Generation} task~\cite{waymo2025scenariogen}, the context $\mathcal C$ consists of a map, the types of $N$ agents and the current and past states of the ego vehicle (position, heading, size and velocity). Given $\mathcal C$, a scene initializer samples the other agents' initial states. Starting from the resulting scene $\mathcal X=\{\bm x_i\}_{i=1}^N$, the closed-loop policy generates the joint trajectory $\tau$ of all agents, including the ego vehicle. Each agent's trajectory consists of a sequence of states and actions. The joint distribution factors as
\begin{equation}
 p_{\phi,\psi}(\mathcal X,\tau\mid\mathcal C)
 =p_\phi(\mathcal X\mid\mathcal C)\,
 p_\psi(\tau\mid\mathcal X,\mathcal C),
 \label{eq:sim_joint}
\end{equation}
where $\phi$ parameterizes the scene initializer and $\psi$ the policy. In the Waymo \emph{Sim Agents} task~\cite{montali2023wosac}, the log provides $\mathcal X$ and the histories of all agents. We include these histories in $\mathcal C$ and model only the second factor. This task lets us evaluate the policy independently of errors in scene initialization.

\subsection{Flow-Matching Generators}
\label{sec:flow}
The first factor describes a distribution over continuous initial states. Flow matching~\cite{lipman2023flow} can learn a velocity field that transports samples from a noise distribution to a target distribution.
Rectified flow~\cite{liu2023rectified} interpolates between a clean data sample $\bm{X}_0$ and Gaussian noise $\bm{X}_1$ at the constant velocity $\bm X_1-\bm X_0$. At a flow time $t$ drawn uniformly from $[0,1]$, the sample is $\bm{X}_t=(1-t)\bm{X}_0+t\bm{X}_1$. A network $\bm v_\phi$ conditioned on the context $\mathcal C$ learns this velocity by minimizing the loss
\begin{equation}
  \mathcal{L}_{\mathrm{fm}}(\phi)=\E_{t,(\bm{X}_0,\mathcal C),\bm{X}_1}\bigl\lVert \bm v_\phi(\bm{X}_t,t,\mathcal{C})-(\bm X_1-\bm X_0)\bigr\rVert_2^2 ,
\end{equation}
where the clean sample and its context $(\bm X_0,\mathcal C)$ are drawn from the logged training scenes $\mathcal D$. New samples are then generated by integrating the velocity from noise ($t=1$) to data ($t=0$), for example with the Euler method~\cite{liu2023rectified}.

Alternatively, a network $D_\phi$ can predict the clean sample, $\hat{\bm X}_0=D_\phi(\bm X_t,t,\mathcal C)$~\cite{salimans2022progressive}. Clean data tend to lie near a low-dimensional manifold, whereas noise and velocities do not, so the clean sample can be easier to predict~\cite{li2026jit}. Since $\bm X_1-\bm X_0=(\bm X_t-\bm X_0)/t$ for $t>0$, the predicted clean sample also yields a velocity estimate
\begin{equation}
  \bm v_\phi(\bm X_t,t,\mathcal C)=\frac{\bm X_t-\hat{\bm X}_0}{\max(t,t_{\min})},
  \label{eq:x0_velocity}
\end{equation}
where a small constant $t_{\min}$ avoids division by a vanishing~$t$~\cite{li2026jit}.

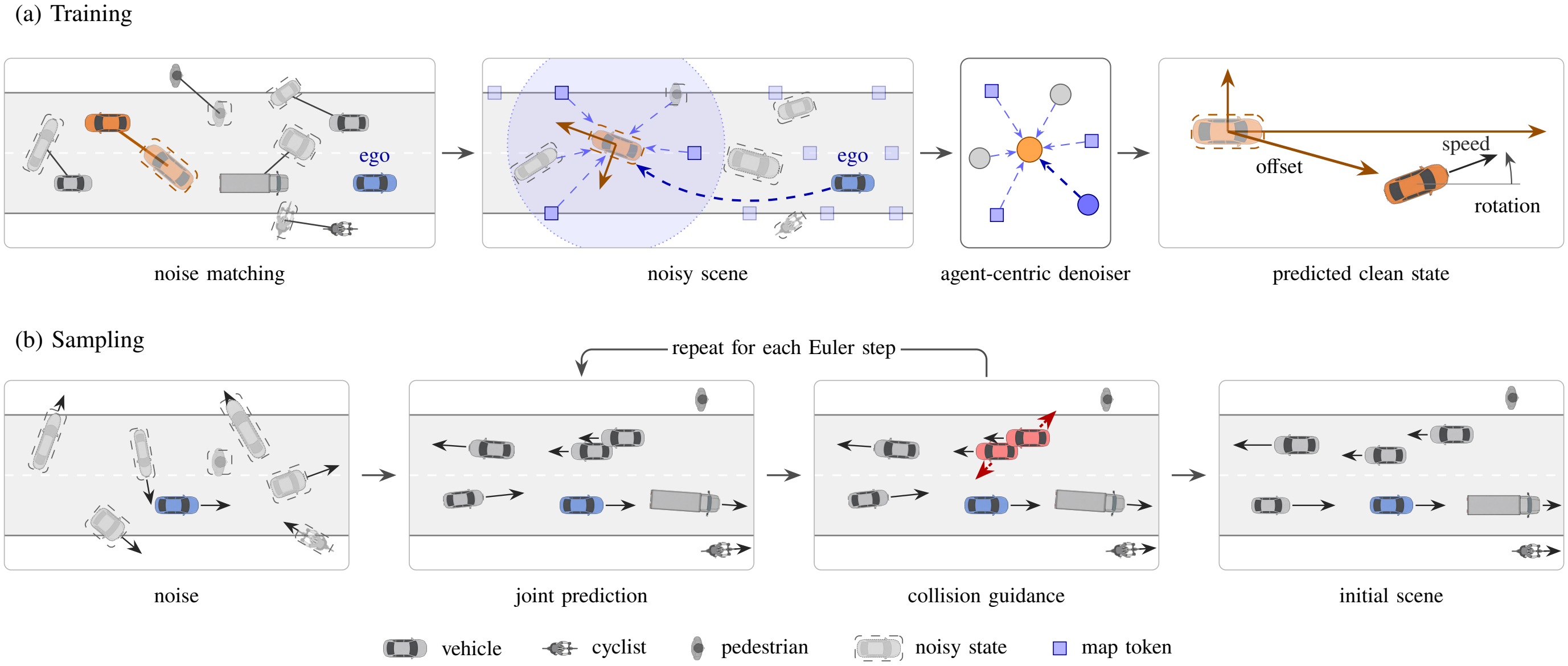
\begin{figure*}[t]
\centering
\resizebox{\textwidth}{!}{%
\begin{tikzpicture}[x=1mm,y=1mm,>=Stealth,font=\scriptsize,
  veh/.style={rectangle, rounded corners=0.35mm, inner sep=0pt, draw=black!70, fill=black!22, line width=0.3pt},
  cyc/.style={rectangle, rounded corners=0.25mm, inner sep=0pt, draw=black!70, fill=black!22, line width=0.3pt},
  ped/.style={circle, inner sep=0pt, draw=black!70, fill=black!22, line width=0.3pt},
  noi/.style={dashed, fill opacity=0.35},
  sdc/.style={veh, fill=blue!55, draw=blue!50!black},
  foc/.style={veh, dashed, fill=orange!35, draw=orange!60!black},
  focc/.style={veh, fill=orange!75, draw=orange!50!black},
  bad/.style={veh, fill=red!45, draw=red!70!black},
  spd/.style={->, line width=0.45pt, black!85},
  capt/.style={font=\scriptsize, align=center},
  hdr/.style={font=\footnotesize, anchor=west},
  rel/.style={blue!60, dashed, line width=0.4pt, -{Stealth[length=1.3mm]}},
  sdcedge/.style={blue!70!black, dashed, line width=0.75pt, -{Stealth[length=1.8mm]}},
  flow/.style={->, line width=0.6pt, black!70},
  gn/.style={circle, draw=black!60, fill=black!18, line width=0.35pt, inner sep=0pt, minimum size=2.4mm},
  gm/.style={rectangle, draw=blue!60!black, fill=blue!30, line width=0.3pt, inner sep=0pt, minimum size=1.5mm},
  ge/.style={blue!60, densely dashed, line width=0.4pt, -{Stealth[length=1.2mm]}}]

\newcommand{\agimg}[3]{\csname trafficicon@#1\endcsname{width=#2mm,height=#3mm}}
\expandafter\def\csname agk@veh\endcsname#1#2{\agimg{car_grey}{#1}{#2}}
\expandafter\def\csname agk@sdc\endcsname#1#2{\agimg{car_blue}{#1}{#2}}
\expandafter\def\csname agk@bad\endcsname#1#2{\agimg{car_red}{#1}{#2}}
\expandafter\def\csname agk@vnoi\endcsname#1#2{\agimg{car_noise}{#1}{#2}}
\expandafter\def\csname agk@trk\endcsname#1#2{\agimg{truck_grey}{#1}{#2}}
\expandafter\def\csname agk@cyc\endcsname#1#2{\includegraphics[width=1.45\dimexpr#1mm\relax]{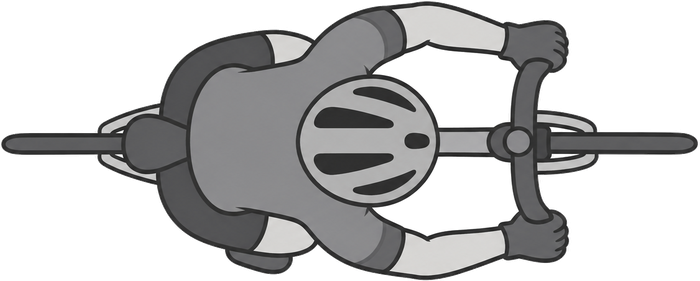}}
\expandafter\def\csname agk@cnoi\endcsname#1#2{\includegraphics[width=1.3\dimexpr#1mm\relax]{figs/elements/cyclist.png}}
\expandafter\def\csname agk@ped\endcsname#1#2{\includegraphics[height=1.7\dimexpr#2mm\relax]{figs/elements/pedestrian.png}}
\expandafter\def\csname agk@pnoi\endcsname#1#2{\includegraphics[height=1.4\dimexpr#2mm\relax]{figs/elements/pedestrian.png}}
\expandafter\def\csname ago@veh\endcsname{1}\expandafter\def\csname ago@sdc\endcsname{1}\expandafter\def\csname ago@bad\endcsname{1}\expandafter\def\csname ago@vnoi\endcsname{1}
\expandafter\def\csname ago@trk\endcsname{1}\expandafter\def\csname ago@cyc\endcsname{1}\expandafter\def\csname ago@ped\endcsname{1}
\expandafter\def\csname ago@cnoi\endcsname{0.5}\expandafter\def\csname ago@pnoi\endcsname{0.5}
\expandafter\def\csname agd@vnoi\endcsname{1}\expandafter\def\csname agd@cnoi\endcsname{1.3}\expandafter\def\csname agd@pnoi\endcsname{1.2}
\newcommand{\ag}[7]{%
  \node[inner sep=0pt, rotate=#4, opacity=\csname ago@#1\endcsname] at (#2,#3) {\csname agk@#1\endcsname{#5}{#6}};
  \ifcsname agd@#1\endcsname \node[draw=black!60, dashed, line width=0.35pt, rounded corners=0.5mm, inner sep=0pt, minimum width=\csname agd@#1\endcsname\dimexpr#5mm\relax+0.5mm, minimum height=\csname agd@#1\endcsname\dimexpr#6mm\relax+0.5mm, rotate=#4] at (#2,#3) {};\fi
  \ifdim#7pt>0pt \draw[spd] ($(#2,#3)+(#4:#5/2+0.3)$)--++(#4:#7);\fi}
\newcommand{\road}[3]{%
  \begin{scope}[shift={(#1,#2)}]
  \fill[black!6] (0,3) rectangle (#3,17);
  \draw[black!50, line width=0.5pt] (0,3)--(#3,3) (0,17)--(#3,17);
  \draw[white, dashed, line width=0.55pt] (0,10)--(#3,10);
  \draw[black!30, line width=0.3pt, rounded corners=0.8mm] (0,-1) rectangle (#3,21);
  \end{scope}}

\begin{scope}[yshift=-3.6mm] %
\begin{scope}[shift={(44,-6.5)}]
  \ag{veh}{2.5}{0}{0}{5}{2.4}{0} \node[anchor=west] at (5.5,0) {vehicle};
  \ag{cyc}{20.5}{0}{0}{2.8}{1.1}{0} \node[anchor=west] at (23,0) {cyclist};
  \ag{ped}{36.5}{0}{0}{1.6}{1.6}{0} \node[anchor=west] at (38,0) {pedestrian};
  \ag{vnoi}{57.5}{0}{0}{5}{2.4}{0} \node[anchor=west] at (60.5,0) {noisy state};
  \node[gm] at (78.5,0) {}; \node[anchor=west] at (79.8,0) {map token};
\end{scope}

\node[hdr] at (0,67) {(a) Training};
\road{0}{41}{50}
\begin{scope}[shift={(0,41)}]
  \draw[black!75, line width=0.5pt] (4.5,11)--(8,6.5) (34,11)--(29,6.5) (32.5,17)--(40,13.5);
  \draw[black!75, line width=0.5pt] (25,14.6)--(20,19) (32.5,2.2)--(39,1.2);
  \draw[orange!70!black, line width=0.9pt] (19,8.5)--(12,13.5);
  \ag{sdc}{43}{6.5}{0}{5}{2.4}{0}
  \ag{veh}{8}{6.5}{0}{4.4}{2.2}{0}
  \ag{trk}{29}{6.5}{0}{8}{2.8}{0}
  \node[inner sep=0pt, rotate=180] at (12,13.5) {\agimg{car_orange}{5.2}{2.4}};
  \ag{veh}{40}{13.5}{180}{4.6}{2.3}{0}
  \ag{ped}{20}{19}{0}{1.6}{1.6}{0}
  \ag{cyc}{39}{1.2}{0}{2.8}{1.1}{0}
  \node[font=\scriptsize, text=blue!60!black, anchor=south, inner sep=0.6pt] at (43,8.2) {ego};
  \ag{vnoi}{4.5}{11}{65}{6.5}{1.8}{0}
  \ag{vnoi}{34}{11}{-30}{4}{3.2}{0}
  \node[inner sep=0pt, rotate=140, opacity=0.5] at (19,8.5) {\agimg{car_orange}{6.6}{2.8}};
  \node[draw=orange!70!black, dashed, line width=0.5pt, rounded corners=0.8mm, minimum width=7mm, minimum height=3.2mm, inner sep=0pt, rotate=140] at (19,8.5) {};
  \ag{vnoi}{32.5}{17}{215}{3.6}{2}{0}
  \ag{pnoi}{25}{14.6}{0}{2.2}{2.2}{0}
  \ag{cnoi}{32.5}{2.2}{70}{3.6}{1.5}{0}
\end{scope}
\node[capt, anchor=north, inner sep=0pt] at (25,38) {noise matching};
\draw[flow] (50.8,51)--(54.6,51);
\begin{scope}[shift={(55.5,41)}]
  \fill[black!6] (0,3) rectangle (50,17);
  \draw[black!50, line width=0.5pt] (0,3)--(50,3) (0,17)--(50,17);
  \draw[white, dashed, line width=0.55pt] (0,10)--(50,10);
  \begin{scope}\clip[rounded corners=0.8mm] (0,-1) rectangle (50,21); \fill[blue!45, opacity=0.16] (15.5,11) circle (12.6); \draw[blue!45, line width=0.4pt, densely dotted] (15.5,11) circle (12.6);\end{scope}
  \draw[black!30, line width=0.3pt, rounded corners=0.8mm] (0,-1) rectangle (50,21);
  \foreach \p in {(31,3),(40,3),(48,3),(34,17),(46,17),(1.4,17),(38,10),(47.5,10)} \node[gm, opacity=0.4] at \p {};
  \node[gm] (mu) at (9.2,17) {}; \node[gm] (mr) at (24.6,10) {};
  \ag{sdc}{43}{6.5}{0}{5}{2.4}{0}
  \ag{vnoi}{6.25}{8.75}{32.5}{5.45}{2}{0}
  \ag{vnoi}{31.5}{8.75}{-15}{6}{3}{0}
  \ag{vnoi}{36.25}{15.25}{197.5}{4.1}{2.15}{0}
  \ag{pnoi}{22.5}{16.8}{0}{1.9}{1.9}{0}
  \ag{cnoi}{35.75}{1.7}{35}{3.2}{1.3}{0}
  \node[gm] (mt) at (8,3) {};
  \node[inner sep=0pt, rotate=160, opacity=0.5] (f) at (15.5,11) {\agimg{car_orange}{5.9}{2.6}};
  \node[draw=orange!70!black, dashed, line width=0.5pt, rounded corners=0.9mm, minimum width=6.4mm, minimum height=3mm, inner sep=0pt, rotate=160] (fo) at (15.5,11) {};
  \draw[rel] (8.6,9.4)--(fo); \draw[rel] (22,15.9)--(fo); \draw[rel] (mt)--(fo); \draw[rel] (mu)--(fo); \draw[rel] (mr)--(fo);
  \draw[sdcedge] (40.4,5.9) .. controls (32,3.4) and (24,4.2) .. (17.8,8.7);
  \draw[->, orange!60!black, line width=0.7pt] (15.5,11)--++(160:7.5);
  \draw[->, orange!60!black, line width=0.7pt] (15.5,11)--++(250:5.6);
  \node[font=\scriptsize, text=blue!60!black, anchor=south, inner sep=0.6pt] at (43,8.2) {ego};
\end{scope}
\node[capt, anchor=north, inner sep=0pt] at (80.5,38) {noisy scene};
\draw[flow] (106.3,51)--(110.1,51);
\node[draw=black!60, fill=white, rounded corners=1mm, minimum width=17.4mm, minimum height=22mm] (den) at (119.7,51) {};
\begin{scope}[shift={(111,51)}]
  \node[gn] (g1) at (2.2,-0.6) {};
  \node[gn] (g2) at (11.6,6.8) {};
  \node[gm] (m1) at (4.2,-7.2) {};
  \node[gm] (m2) at (3.6,7.2) {};
  \node[gm] (m3) at (15.2,1.4) {};
  \node[gn, fill=blue!55, draw=blue!50!black] (g0) at (14.8,-6.0) {};
  \node[gn, fill=orange!70, draw=orange!60!black, minimum size=2.9mm] (gi) at (8.0,0.4) {};
  \foreach \n in {g1,g2,m1,m2,m3} \draw[ge] (\n)--(gi);
  \draw[blue!70!black, dashed, line width=0.75pt, -{Stealth[length=1.5mm]}] (g0)--(gi);
\end{scope}
\node[capt, anchor=north, inner sep=0pt] at (119.7,38) {agent-centric denoiser};
\draw[flow] (129.2,51)--(133,51);
\begin{scope}[shift={(134,41)}]
  \draw[black!30, line width=0.3pt, rounded corners=0.8mm] (0,-1) rectangle (47,21);
  \draw[->, orange!60!black, line width=0.7pt] (8,12.5)--(45,12.5);
  \draw[->, orange!60!black, line width=0.7pt] (8,12.5)--(8,19.8);
  \node[inner sep=0pt, opacity=0.5] at (8,12.5) {\agimg{car_orange}{8}{3.5}};
  \node[draw=orange!70!black, dashed, line width=0.5pt, rounded corners=1.2mm, minimum width=8.4mm, minimum height=3.9mm, inner sep=0pt] at (8,12.5) {};
  \node[inner sep=0pt, rotate=20] (c) at (29.94,6.4) {\agimg{car_orange}{7.6}{3.5}};
  \draw[->, orange!60!black, line width=0.9pt] (8,12.5)--($(8,12.5)!0.8!(29.94,6.4)$);
  \node[font=\scriptsize, anchor=north east, inner sep=0.6pt] at (17,9.6) {offset};
  \draw[spd, line width=0.6pt] ($(29.94,6.4)+(20:4)$)--++(20:6) node[above, pos=0.35, font=\scriptsize] {speed};
  \draw[black!50, line width=0.3pt] (29.94,6.4)--++(0:12);
  \draw[->, black!70, line width=0.4pt] (40.94,6.4) arc (0:20:11);
  \node[font=\scriptsize, anchor=north] at (40.5,6.0) {rotation};
\end{scope}
\node[capt, anchor=north, inner sep=0pt] at (157.5,38) {predicted clean state};

\end{scope}
\node[hdr] at (0,25.5) {(b) Sampling};
\foreach \k in {0,1,2,3} {\road{\k*47}{0}{40}}
\foreach \k in {0,1,2} {\draw[flow] (\k*47+41.5,10)--(\k*47+45.5,10);}
\draw[flow, rounded corners=1.2mm] (114,21.4)--(114,24.6)--(67,24.6)--(67,21.4);
\node[font=\scriptsize, fill=white, inner sep=1.5pt] at (90.5,24.6) {repeat for each Euler step};
\begin{scope}[shift={(0,0)}]
  \ag{sdc}{20}{6.5}{0}{5}{2.4}{3.5}
  \ag{vnoi}{5}{14}{70}{6.8}{1.8}{2}
  \ag{vnoi}{12}{4.2}{-40}{3.8}{3.1}{3}
  \ag{vnoi}{28}{15.5}{120}{7.5}{2.2}{1}
  \ag{vnoi}{33}{9}{20}{4}{2.9}{4}
  \ag{vnoi}{16}{12.5}{-80}{5.5}{1.6}{3}
  \ag{cnoi}{36}{2.5}{150}{3.8}{1.6}{2}
  \ag{pnoi}{25}{11.5}{0}{2.3}{2.3}{0}
  \node[capt, anchor=north, inner sep=0pt] at (20,-3) {noise};
\end{scope}
\begin{scope}[shift={(47,0)}]
  \ag{sdc}{20}{6.5}{0}{5}{2.4}{3.5}
  \ag{veh}{6.3}{7.2}{6}{4.6}{2.2}{4.5}
  \ag{trk}{32}{6.9}{-4}{8}{2.9}{3}
  \ag{veh}{9.5}{13.1}{176}{5.2}{2.4}{4}
  \ag{veh}{21.2}{12.75}{180}{4.8}{2.3}{2.4}
  \ag{veh}{24.8}{14.3}{180}{5}{2.4}{2.4}
  \ag{cyc}{36}{1.3}{4}{2.9}{1.2}{2}
  \ag{ped}{34}{18.8}{0}{1.6}{1.6}{0}
  \node[capt, anchor=north, inner sep=0pt] at (20,-3) {joint prediction};
\end{scope}
\begin{scope}[shift={(94,0)}]
  \ag{sdc}{20}{6.5}{0}{5}{2.4}{3.5}
  \ag{veh}{6.3}{7.2}{6}{4.6}{2.2}{4.5}
  \ag{trk}{32}{6.9}{-4}{8}{2.9}{3}
  \ag{veh}{9.5}{13.1}{176}{5.2}{2.4}{4}
  \ag{bad}{21.2}{12.75}{180}{4.8}{2.3}{2.4}
  \ag{bad}{24.8}{14.3}{180}{5}{2.4}{2.4}
  \ag{cyc}{36}{1.3}{4}{2.9}{1.2}{2}
  \ag{ped}{34}{18.8}{0}{1.6}{1.6}{0}
  \draw[->, red!70!black, dash pattern=on 1.3pt off 0.7pt, line width=0.8pt] (20.6,11.4)--++(225:2.7);
  \draw[->, red!70!black, dash pattern=on 1.3pt off 0.7pt, line width=0.8pt] (26.2,15.6)--++(45:2.7);
  \node[capt, anchor=north, inner sep=0pt] at (20,-3) {collision guidance};
\end{scope}
\begin{scope}[shift={(141,0)}]
  \ag{sdc}{20}{6.5}{0}{5}{2.4}{3.5}
  \ag{veh}{6}{6.5}{0}{4.4}{2.2}{5}
  \ag{trk}{33}{6.5}{0}{8.5}{2.9}{2.2}
  \ag{veh}{9}{13.5}{180}{5.2}{2.4}{4.5}
  \ag{veh}{19.3}{12.3}{180}{4.8}{2.3}{2.4}
  \ag{veh}{27}{14.7}{180}{5}{2.4}{2.4}
  \ag{cyc}{36}{1.2}{0}{2.8}{1.1}{2}
  \ag{ped}{34}{19}{0}{1.6}{1.6}{0}
  \node[capt, anchor=north, inner sep=0pt] at (20,-3) {initial scene};
\end{scope}
\end{tikzpicture}}
\caption{\textbf{Agent-Centric Flow.} Black arrows attached to agents show speed. (a) Each noise sample is matched to a logged agent of the same type, and interpolating each pair gives the noisy scene. For the orange agent, the denoiser receives the relative poses of the agents (circles) and map tokens in its neighborhood (disc). It also receives the relative pose of the ego vehicle (blue) at any distance. It predicts the offset and rotation in the agent's own frame (orange axes), together with its size and speed. (b) The denoiser predicts all non-ego agents jointly, and guidance moves overlapping vehicles (red) apart (dashed red arrows) before each Euler step.}
\label{fig:acf}
\end{figure*}

\subsection{Next-Token Prediction Policies}
\label{sec:bc}
The second factor in~\eqref{eq:sim_joint} describes how the scene evolves over $S$ time steps. At step $s$, the history $h_s$ contains $\mathcal X$ and the states and actions generated so far. Given $h_s$ and $\mathcal C$, the policy $\pi_\psi$ samples the agents' actions $a_{i,s}$ independently. Each action determines its agent's states over that time step. Because all agents observe the updated scene at the next step, their trajectories can remain dependent even when their actions at each step are conditionally independent. The joint trajectory probability is
\begin{equation}
 p_\psi(\tau\mid\mathcal X,\mathcal C)=
 \prod_{s=0}^{S-1}\prod_{i=1}^{N}\pi_\psi(a_{i,s}\mid h_s,\mathcal C).
 \label{eq:rollout}
\end{equation}
A widely used model for $\pi_\psi$ is next-token prediction~\cite{seff2023motionlm,philion2024trajeglish,wu2024smart}. To represent several plausible behaviors at once, it predicts a categorical distribution over a fixed vocabulary of motion tokens. Each token describes the motion of an agent over one time step. BC pre-trains such a policy by minimizing the next-token cross-entropy over logged scenes
\begin{equation}
  \mathcal{L}_{\mathrm{bc}}(\psi)=-\E_{\mathcal D}\Bigl[\sum_{s}\sum_{i}\log\pi_\psi\bigl(a^{*}_{i,s}\mid h^{*}_s,\mathcal{C}\bigr)\Bigr],
  \label{eq:ce}
\end{equation}
where $a^{*}_{i,s}$ is the token for agent $i$'s logged motion and $h^{*}_s$ is the logged history before step $s$.

\subsection{Distributional Realism Measure}
\label{sec:population}
\label{sec:measure}
The BC objective matches the policy's actions to the logged actions at logged histories. In closed loop, however, each action shapes the history used to predict subsequent actions, so matching logged actions at logged histories does not ensure that the trajectory distributions match. Distributional realism is the agreement between selected feature distributions of the simulated and logged trajectories. To assess it, the Waymo \emph{Sim Agents} task uses RMM~\cite{montali2023wosac,waymo2025simagentsleaderboard}. RMM scores logged observations under feature distributions estimated from a pool $\mathcal P=(\tau^1,\dots,\tau^G)$ of $G$ independent policy rollouts from the same initial scene.

RMM scores a subset of agents, called evaluated agents, on several trajectory features $f$, such as speed and collision. For each feature, the simulated observations of an evaluated agent from all rollouts form one histogram $j$. Its bin $k$ contains $C_{jk}$ simulated observations, and $m_{jk}$ valid logged observations fall into the same bin. The index $j$ runs over the histograms of one feature. With the official bins and pseudocounts $\beta_f>0$~\cite{waymo2025metricscode}, the probability of bin $k$ is
\begin{equation}
 p_{jk}=\frac{C_{jk}+\beta_f}{\sum_{k'} C_{jk'}+K_f\beta_f},
 \label{eq:fr_prob}
\end{equation}
where $K_f$ is the number of bins. The likelihood $L_f$ of the feature is the geometric mean of the probabilities of all its valid logged observations,
\begin{equation}
 L_f=\prod_{j,k}p_{jk}^{\,m_{jk}/M_f},
 \label{eq:fr_like}
\end{equation}
where $M_f=\sum_{j,k}m_{jk}>0$. Pooling observations in each histogram couples the rollouts, while the geometric mean couples the evaluated agents. With feature weights $\lambda_f$, RMM is the weighted sum
\begin{equation}
  R(\mathcal P) = \sum_f \lambda_f L_f.
  \label{eq:meta}
\end{equation}
The Waymo \emph{Scenario Generation} task uses the scenario-generation realism meta-metric (SG-RMM)~\cite{waymo2025scenariogen}, which has the same form but evaluates all agents and pools their observations in one histogram per feature.

\subsection{Policy Optimization with Rollout-Level Credits}
\label{sec:rollout_rewards}
Recent methods~\cite{pei2026smartr1,ahmadi2026rlftsim} fine-tune policies with credits derived from RMM. For a fixed initial scene $\mathcal X$, context $\mathcal C$ and log, our objective is to maximize the expected pool reward
\begin{equation}
  J(\psi)=\E_{\tau^1,\dots,\tau^G\sim p_\psi(\cdot\mid\mathcal{X},\mathcal{C})}\bigl[R(\mathcal{P})\bigr].
  \label{eq:objective}
\end{equation}
The pool reward $R(\mathcal P)$ alone does not specify how much each action contributed. Policy-gradient methods~\cite{williams1992reinforce} use an advantage $\hat A_{g,i,s}$ to weight the gradient contribution of the action taken by agent $i$ at step $s$ in rollout $g$. A positive advantage encourages the action and a negative one discourages it.

Proximal policy optimization (PPO)~\cite{schulman2017ppo} is a widely used policy-gradient method that improves sample efficiency by making several policy updates with rollouts from one sampling policy $\pi_{\mathrm{old}}$. Each update of the current policy $\pi_\psi$ minimizes
\begin{equation}
  \mathcal L_{\mathrm{ppo}}(\psi)=-\hat{\E}\Bigl[\min\bigl(\zeta_{g,i,s}\hat A_{g,i,s},\,[\zeta_{g,i,s}]_{1-\kappa}^{1+\kappa}\hat A_{g,i,s}\bigr)\Bigr],
  \label{eq:ppo}
\end{equation}
where $\hat{\E}$ averages over evaluated agents' actions. The ratio $\zeta_{g,i,s}$ is the probability of the sampled action under $\pi_\psi$ divided by its probability under $\pi_{\mathrm{old}}$. The brackets clip this ratio to $[1-\kappa,1+\kappa]$ to discourage large policy changes.

While PPO specifies how to use advantages, the credit assignment method determines how to compute them from the reward. It assigns each evaluated action a credit $A_{g,i,s}$, and standardizing the credits gives the advantages $\hat A_{g,i,s}$. The following three methods derive one credit $A_g$ per rollout from RMM and set $A_{g,i,s}=A_g$ for every evaluated action in that rollout.

Let $R_g$ denote the reward of rollout $g$ alone. Applied to individual rollouts, SMART-R1's metric-oriented policy optimization (MPO)~\cite{pei2026smartr1} subtracts a fixed threshold $\alpha$,
\begin{equation}
  A_g^{\mathrm{MPO}}=R_g-\alpha.
  \label{eq:mpo}
\end{equation}
The authors set $\alpha=0.77$, close to the mean reward of their pre-trained model.
For $G\ge2$, REINFORCE leave-one-out (RLOO)~\cite{kool2019buy,ahmadian2024rloo} replaces the fixed threshold with the mean reward of the other rollouts,
\begin{equation}
  A_g^{\mathrm{RLOO}}=R_g-\frac{1}{G-1}\sum_{g'\ne g}R_{g'}.
  \label{eq:rloo}
\end{equation}

For $G\ge2$, RLFTSim's meta-metric leave-one-out (MLOO)~\cite{ahmadi2026rlftsim} instead scores the pool after omitting each rollout in turn. Let $R_{-g}$ denote the pool reward without rollout $g$. MLOO subtracts $R_{-g}$ from the mean of all $G$ leave-one-out rewards,
\begin{equation}
  A_g^{\mathrm{MLOO}}=\frac{1}{G}\sum_{g'=1}^{G}R_{-g'}-R_{-g}.
  \label{eq:mloo}
\end{equation}
Like MPO and RLOO, MLOO cannot distinguish actions within a rollout. A collision can thus penalize agents that are not involved and even actions taken after the collision.

\section{Agent-Centric Flow for Scene Initialization}
\label{sec:method_scenegen}

In the Waymo \emph{Scenario Generation} task, each rollout starts from a generated initial scene, whose realism depends on local relations such as the alignment of vehicles with their lanes and the distances between neighbors. To capture these relations, ACF generates the states of all non-ego agents jointly (Fig.~\ref{fig:acf}), and its denoiser encodes the poses of nearby agents and map elements relative to each agent.

\subsection{Scene Representation}
ACF models the distribution $p_\phi(\mathcal X\mid\mathcal C)$ of the initial states $\mathcal X$ given the context $\mathcal C$. The state of agent $i$ is
\begin{equation}
  \bm{x}_i = \bigl(x_i,\, y_i,\, \cos\theta_i,\, \sin\theta_i,\, \ell_i,\, w_i,\, v_i\bigr) \in \mathbb{R}^7,
\end{equation}
where $\bm p_i=(x_i,y_i)$ is the position, $\theta_i$ the heading, $\ell_i$ the length, $w_i$ the width and $v_i$ the speed, i.e., the velocity along the heading.
As conditioning, ACF uses the map, the agent types (vehicle, pedestrian or cyclist) and the ego state at the initial time. Since the ego state is known, it stays fixed, and only the states of the other agents are generated from noise. All physical states are stored in a common frame defined by the ego vehicle's position and heading. To describe the map near each agent in that agent's frame, we divide the map into segments and encode each as a token $j$ with a planar pose $(\bm p_j,\theta_j)$ and a feature $\bm f_j$ that contains no absolute pose~\cite{wu2024smart}.

\subsection{Flow in Data Space}
Checking vehicle overlap in a latent code~\cite{rowe2025scenariodreamer,jiang2026vectorworld} requires decoding it first. To apply geometric constraints at every sampling step, ACF runs the flow directly on the physical states. Following the clean-sample prediction formulation, the denoiser predicts the clean scene $\hat{\bm X}_0$ at each flow time $t$. This allows us to correct vehicle overlaps in the predicted scene before computing the velocity through~\eqref{eq:x0_velocity}.

In training, the clean scene $\bm X_0$ consists of the logged states $\bm x_{i,0}$ of the non-ego agents. For each of them, we also draw an independent Gaussian noise sample $\bm\epsilon_i$ with the mean and variance of the training data, and $\bm\epsilon$ denotes all noise samples of a scene. The agents form an unordered set, so there is no natural pairing between agents of a given type and noise samples. Arbitrary pairings can associate similar noisy states with substantially different clean states, making denoising ambiguous~\cite{tong2024otcfm,klein2023equivariant}. To reduce this ambiguity, we match noise and agents of the same type within each scene using the Hungarian algorithm~\cite{kuhn1955hungarian} (Fig.~\ref{fig:acf}(a)),
\begin{equation}
  \rho^\star=\operatorname*{arg\,min}_{\rho}\sum_{i}\bigl\lVert\bar{\bm{x}}_{i,0}-\bar{\bm{\epsilon}}_{\rho(i)}\bigr\rVert_2^2,
  \label{eq:matching}
\end{equation}
where $i$ runs over the non-ego agents of one type, $\rho$ permutes their noise samples and the bars denote states standardized with the training mean and standard deviation. Each agent is then interpolated with its matched noise, which gives its noisy state at flow time $t$,
\begin{equation}
  \bm x_{i,t}=(1-t)\,\bm x_{i,0}+t\,\bm\epsilon_{\rho^\star(i)}.
  \label{eq:noisy_state}
\end{equation}
The direction of the interpolated cosine and sine gives the noisy heading $\theta_{i,t}$. Matching keeps the set of noise samples, and agents of the same type are interchangeable. Sampling can therefore still start from Gaussian noise without matching.

From these noisy states and the fixed ego state, the denoiser predicts the clean state $\hat{\bm x}_{i,0}$ of each generated agent. To prevent one part of the state from dominating the training, we use a separate loss with its own weight for each part~\cite{tang2024diffuscene},
\begin{equation}
  \mathcal{L}_{\mathrm{acf}}(\phi) = \E_{t,(\bm X_0,\mathcal C),\bm\epsilon}\Bigl[\lambda(t)\sum_{i}\sum_{k}\lambda_k\,\mathrm{dist}_k\bigl(\hat{\bm{x}}_{i,0}^{k},\bm{x}_{i,0}^{k}\bigr)\Bigr],
  \label{eq:flow_loss}
\end{equation}
where $i$ runs over the non-ego agents and $k$ over the position, the heading (cosine and sine), the size and the speed. To bring these parts to a common scale, each component is divided by its standard deviation in the training set. A squared distance would target the mean of the possible positions. If a vehicle could be in either of two lanes, this mean can lie between them. For the position, $\mathrm{dist}_k$ is therefore the $L_1$ distance, which targets the median in each coordinate and is also used for denoised trajectories in driving~\cite{liao2025diffusiondrive}. The other parts use the squared Euclidean distance. Since collisions and off-road placements depend on the position, it has the largest weight $\lambda_k$. The weight $\lambda(t)\propto1/\max(t,t_{\min})$ emphasizes small flow times, where the predicted scene is close to the final sample.

\subsection{Agent-Centric Denoiser}
\label{sec:acf_denoiser}
In real traffic, no road user has a special frame, and each decides based on its local surroundings. In absolute coordinates, the much larger values of the absolute positions hide this local information, such as the small offset of a vehicle from its lane center. The denoiser $D_\phi$ therefore describes the surroundings of each agent in the agent's own frame and predicts its clean pose in the same frame (Fig.~\ref{fig:acf}(a)).

\paragraph*{\textit{Input}}
The initial feature $\bm f_i$ of agent $i$ embeds only frame-invariant quantities, i.e., its noisy size $(\ell_{i,t},w_{i,t})$ and speed $v_{i,t}$, its type and the flow time $t$. It thus excludes the noisy position $\bm p_{i,t}$ and heading $\theta_{i,t}$.

\paragraph*{\textit{Agent-centric edges}}
The poses, which $\bm f_i$ omits, enter through edges from the nearby map tokens and agents. The feature $\bm r_{ij}$ of the edge from a map token or agent $j$ to agent $i$ embeds the Fourier features~\cite{tancik2020fourier} of the pose of $j$ in the frame~of~$i$
\begin{equation}
  \bigl(\lVert\bm{p}_{j,t}-\bm{p}_{i,t}\rVert,\ \angle(\bm{p}_{j,t}-\bm{p}_{i,t})-\theta_{i,t},\ \theta_{j,t}-\theta_{i,t}\bigr),
\end{equation}
where $\angle$ gives the bearing from the positive $x$-axis. The poses of the map tokens and the ego vehicle are the same for all $t$.

\paragraph*{\textit{Ego edges}}
Since the same local layout can occur at different places, the agent-centric edges do not determine where an agent is located in the scene. To indicate the range in which agents should be generated, every non-ego agent also receives an edge from the ego vehicle at any distance. This edge encodes the pose of the ego vehicle in the agent's frame. A learned embedding distinguishes the ego edges from the agent-centric edges.

\paragraph*{\textit{Layers}}
The denoiser is a graph transformer~\cite{dwivedi2021graphtransformer} whose nodes are the agents and the map tokens. Each layer updates the agent features by two attention blocks with relative poses~\cite{wu2024smart}. Agent $i$ attends first to the nearby map tokens and then to the nearby agents and the ego vehicle. With $\mathcal N_i$ denoting the source nodes of one block, the update is
\begin{equation}
  \bm f_i\leftarrow\bm f_i+\mathrm{Attn}\bigl(\bm f_i,\{(\bm f_j,\bm r_{ij})\}_{j\in\mathcal N_i}\bigr),
  \label{eq:acf_layer}
\end{equation}
where the query is computed from $\bm f_i$ and the keys and values from $\bm f_j$ and $\bm r_{ij}$. A feed-forward network follows each block.

\paragraph*{\textit{Output}}
After the last layer, a multilayer perceptron maps $\bm f_i$ to the clean size $(\hat\ell_{i,0},\hat w_{i,0})$ and speed $\hat v_{i,0}$, an offset $\bm{\delta}_i\in\mathbb{R}^2$ and an angle $\Delta\theta_i$. The offset is expressed in the noisy frame of the agent, so the clean pose is
\begin{equation}
  \hat{\bm{p}}_{i,0}=\bm{p}_{i,t}+\mathrm{Rot}(\theta_{i,t})\,\bm{\delta}_i,\qquad \hat\theta_{i,0}=\theta_{i,t}+\Delta\theta_i,
\end{equation}
where $\mathrm{Rot}(\theta_{i,t})$ rotates by $\theta_{i,t}$ in the plane. The relative edge features and local predictions are invariant to a common planar rotation and translation of the input poses. Reconstruction in the shared frame makes the predicted clean poses equivariant to that transformation.

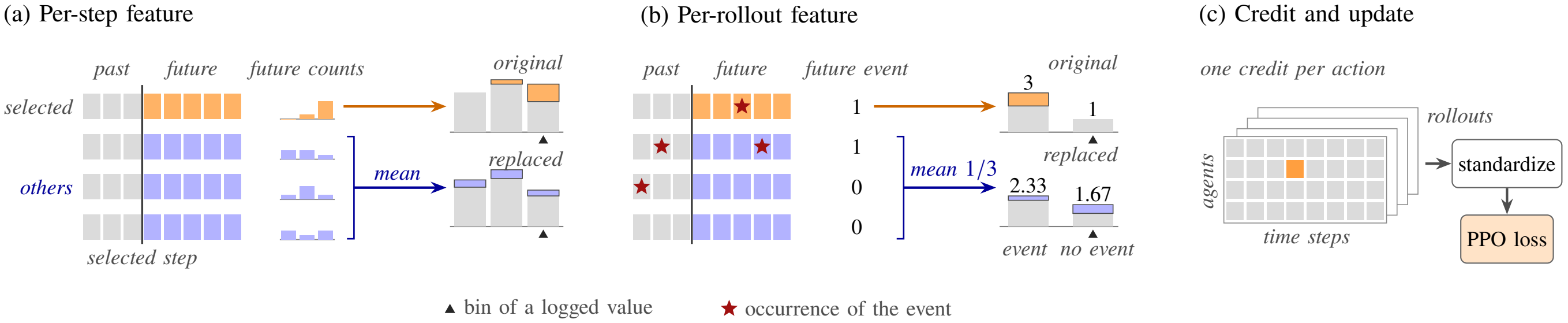
\begin{figure*}[t]
\centering
\definecolor{collred}{HTML}{A01010}
\begin{tikzpicture}[x=1mm, y=1mm,
  font=\scriptsize,
  arr/.style={-{Stealth[length=1.8mm]}, thick, black!70},
  lab/.style={font=\scriptsize\itshape, text=black!70, align=center},
  ttl/.style={font=\footnotesize, anchor=south west},
  box/.style={draw=black!60, rounded corners=2pt, fill=#1, align=center, inner sep=2pt},
  box/.default={white},
  ev/.style={star, star points=5, star point ratio=2.3, fill=collred, draw=none, inner sep=0pt, minimum size=2.05mm}
]
\def\cw{2.3}\def\ch{2.9}
\newcommand{\steprow}[2]{%
  \foreach \c in {0,...,7} {
    \ifnum\c<3 \fill[black!14] (\c*\cw, #1) rectangle ++(\cw-0.35, -\ch);
    \else #2 (\c*\cw, #1) rectangle ++(\cw-0.35, -\ch); \fi }}
\newcommand{\minih}[6]{%
  \draw[black!45, line width=0.35pt] (#1,#2)--++(6.3,0);
  \foreach \k/\h in {0/#4, 1/#5, 2/#6} { \fill[#3] (#1+\k*2.1+0.15,#2) rectangle ++(1.7,\h); }}
\newcommand{\stath}[2]{%
  \draw[black!50, line width=0.4pt] (0,0) -- (13,0);
  \foreach \k/\b/\e in {#2} {
    \fill[black!14] (\k*4.2+0.5,0) rectangle ++(3.6,\b);
    \ifdim\e pt>0pt \filldraw[fill=#1, draw=black!70, line width=0.3pt] (\k*4.2+0.5,\b) rectangle ++(3.6,\e); \fi }
  \foreach \k in {2} { \fill[black!85] (\k*4.2+2.3,-0.35) -- ++(-0.55,-0.95) -- ++(1.1,0) -- cycle; }}

\newcommand{\frrows}[1]{%
  \steprow{0}{\fill[orange!60]} \steprow{-4.6}{#1} \steprow{-9.2}{\fill[blue!30]} \steprow{-13.8}{\fill[blue!30]}
  \draw[line width=0.65pt, black!75] (3*\cw-0.18, 1) -- (3*\cw-0.18, -17.2);
  \node[lab, anchor=south, inner sep=1pt] at (1.5*\cw-0.18, 1.2) {past};
  \node[lab, anchor=south, inner sep=1pt] at (5.5*\cw-0.18, 1.2) {future};}

\node[ttl] at (-0.4, 6.4) {(a) Per-step feature};
\begin{scope}[shift={(10,0)}]
  \frrows{\fill[blue!30]}
  \node[lab, anchor=north, inner sep=1pt] at (3*\cw-0.18, -17.4) {selected step};
  \node[lab, anchor=east, inner sep=1pt] at (-0.8, -1.45) {selected};
  \node[lab, anchor=east, inner sep=1pt, text=blue!60!black] at (-0.8, -10.65) {others};
  \node[lab, anchor=south, inner sep=1pt] at (25.65, 1.2) {future counts};
  \minih{22.5}{-2.9}{orange!60}{0}{0.5}{2.0}
  \minih{22.5}{-7.5}{blue!30}{1.0}{1.0}{0.5}
  \minih{22.5}{-12.1}{blue!30}{0.5}{1.5}{0.5}
  \minih{22.5}{-16.7}{blue!30}{1.0}{0.5}{1.0}
  \draw[blue!60!black, line width=0.5pt] (30.2,-4.9) -- (31,-4.9) -- (31,-16.6) -- (30.2,-16.6);
  \begin{scope}[shift={(42,-4.4)}]
    \stath{orange!60}{0/4.5/0, 1/5.5/0.5, 2/3.5/2.0}
    \node[lab, anchor=south east, inner sep=0pt] at (13,6.6) {original};
  \end{scope}
  \begin{scope}[shift={(42,-15.2)}]
    \stath{blue!30}{0/4.5/0.833, 1/5.5/1.0, 2/3.5/0.667}
    \node[lab, anchor=south east, inner sep=0pt] at (13,6.4) {replaced};
  \end{scope}
  \draw[arr, orange!80!black] (29.8,-1.45) -- (41.6,-1.45);
  \draw[arr, blue!60!black] (31,-10.75) -- (41.6,-10.75);
  \node[lab, text=blue!60!black, anchor=south, inner sep=1pt] at (36.0,-10.3) {mean};
\end{scope}

\begin{scope}[shift={(73,0)}]
  \node[ttl] at (-0.4, 6.4) {(b) Per-rollout feature};
  \frrows{\fill[blue!30]}
  \node[ev] at (5.5*\cw-0.18, -1.45) {};
  \node[ev] at (6.5*\cw-0.18, -6.05) {};
  \node[ev] at (1.5*\cw-0.18, -6.05) {};  %
  \node[ev] at (0.5*\cw-0.18, -10.65) {};  %
  \node[lab, anchor=south, inner sep=1pt] at (25.65, 1.2) {future event};
  \node[inner sep=0pt] at (25.65,-1.45) {1};
  \node[inner sep=0pt] at (25.65,-6.05) {1};
  \node[inner sep=0pt] at (25.65,-10.65) {0};
  \node[inner sep=0pt] at (25.65,-15.25) {0};
  \draw[blue!60!black, line width=0.5pt] (30.2,-4.9) -- (31,-4.9) -- (31,-16.6) -- (30.2,-16.6);
  \begin{scope}[shift={(42,-4.4)}]
    \draw[black!50, line width=0.4pt] (0,0) -- (13.6,0);
    \fill[black!14] (1.0,0) rectangle ++(4.6,3.0); \filldraw[fill=orange!60, draw=black!70, line width=0.3pt] (1.0,3.0) rectangle ++(4.6,1.5);
    \fill[black!14] (8.4,0) rectangle ++(4.6,1.5);
    \node[anchor=south, inner sep=0.8pt] at (3.3,4.5) {3}; \node[anchor=south, inner sep=0.8pt] at (10.7,1.5) {1};
    \fill[black!85] (10.7,-0.35) -- ++(-0.55,-0.95) -- ++(1.1,0) -- cycle;
    \node[lab, anchor=south east, inner sep=0pt] at (13.6,6.6) {original};
  \end{scope}
  \begin{scope}[shift={(42,-15.2)}]
    \draw[black!50, line width=0.4pt] (0,0) -- (13.6,0);
    \fill[black!14] (1.0,0) rectangle ++(4.6,3.0); \filldraw[fill=blue!30, draw=black!70, line width=0.3pt] (1.0,3.0) rectangle ++(4.6,0.5);
    \fill[black!14] (8.4,0) rectangle ++(4.6,1.5); \filldraw[fill=blue!30, draw=black!70, line width=0.3pt] (8.4,1.5) rectangle ++(4.6,1.0);
    \node[anchor=south, inner sep=0.8pt] at (3.3,3.5) {2.33}; \node[anchor=south, inner sep=0.8pt] at (10.7,2.5) {1.67};
    \node[lab, anchor=south east, inner sep=0pt] at (13.6,6.9) {replaced};
    \fill[black!85] (10.7,-0.35) -- ++(-0.55,-0.95) -- ++(1.1,0) -- cycle;
    \node[lab, anchor=north, inner sep=1pt] at (2.9,-1.5) {event}; \node[lab, anchor=north, inner sep=1pt] at (11.2,-1.5) {no event};
  \end{scope}
  \draw[arr, orange!80!black] (27.6,-1.45) -- (41.6,-1.45);
  \draw[arr, blue!60!black] (31,-10.75) -- (41.6,-10.75);
  \node[lab, text=blue!60!black, anchor=south west, inner sep=1pt] at (31.4,-10.3) {mean $1/3$};
\end{scope}

\begin{scope}[shift={(137,0)}]
  \node[ttl] at (-0.4, 6.4) {(c) Credit and update};
  \node[lab, anchor=south west, inner sep=1pt] at (0.6, 1.2) {one credit per action};
  \begin{scope}[shift={(4,-5.2)}]
    \foreach \o in {3.6,2.4,1.2} { \draw[black!45, line width=0.3pt, fill=white] (\o,\o) rectangle ++(8*\cw-0.05, -4*2.4-0.3); }
    \fill[white] (-0.3,0.3) rectangle ++(8*\cw+0.25, -4*2.4-0.3);
    \draw[black!45, line width=0.3pt] (-0.3,0.3) rectangle ++(8*\cw+0.25, -4*2.4-0.3);
    \foreach \a in {0,...,3} { \foreach \c in {0,...,7} { \fill[black!14] (\c*\cw, -\a*2.4) rectangle ++(\cw-0.35, -2.05); } }
    \fill[orange!75] (3*\cw, -2.4) rectangle ++(\cw-0.35, -2.05);
    \node[lab, anchor=north, inner sep=1pt] at (4*\cw,-9.9) {time steps};
    \node[lab, rotate=90, anchor=south, inner sep=1pt] at (-0.6,-4.8) {agents};
    \node[lab, anchor=south west, inner sep=0.6pt] at (8*\cw+4.3,1.6) {rollouts};
  \end{scope}
  \draw[arr] (26.8,-8.0) -- (29.8,-8.0);
  \node[box, anchor=west, minimum height=5.5mm] (pg) at (29.8,-8.0) {standardize};
  \draw[arr] (pg.south) -- ++(0,-3.0);
  \node[box=orange!22, anchor=north, minimum height=5.5mm] at ($(pg.south)+(0,-3.0)$) {PPO loss};
\end{scope}

\begin{scope}[shift={(52,-24.6)}]
  \fill[black!85] (0,0.55) -- ++(-0.6,-1.05) -- ++(1.2,0) -- cycle; \node[lab, font=\scriptsize, anchor=west, inner sep=1pt] at (1.2,0) {bin of a logged value};
  \node[ev] at (32,0) {}; \node[lab, font=\scriptsize, anchor=west, inner sep=1pt] at (33.4,0) {occurrence of the event};
\end{scope}
\end{tikzpicture}
\caption{\textbf{FR credit for one action.} Each row in (a) and (b) shows the same agent in one rollout. FR replaces the future contribution of the selected rollout (orange) with the mean of the other three (blue). (a) FR averages the future counts separately for each bin. In the selected rollout, four of the five future observations fall in the bin of the logged value. The replacement lowers the count of this bin and thus the feature likelihood, so this feature contributes positively to the credit of the selected action. (b) The agent collides after the selected step in the selected rollout and in one other rollout, which also collides before it. In a third rollout, it collides only before the selected step, so its future event is 0. Replacing 1 with $1/3$ raises the count of the logged outcome, no collision, from 1 to 1.67. The collision likelihood rises, so this feature contributes negatively. If the agent had already collided before the selected step in the selected rollout, the collision would contribute no credit. (c) The standardized credits serve as advantages in the PPO loss.}
\label{fig:fr}
\end{figure*}

\subsection{Sampling with Collision Guidance}
To reduce vehicle overlap, we correct the predicted clean scene $\hat{\bm X}_0$ before each of the uniform Euler steps (Fig.~\ref{fig:acf}(b)). The correction adjusts only the positions of the generated vehicles using several gradient descent steps on the collision penalty
\begin{equation}
  \mathcal{L}_{\mathrm{coll}}(\hat{\bm{X}}_0)=\sum_{\{i,j\}}\bigl[\max\bigl(0,\ \eta_{ij}-d_{ij}\bigr)\bigr]^2,
\end{equation}
where the sum covers all vehicle pairs. To measure the distance $d_{ij}$ between vehicles $i$ and $j$, each vehicle $u\in\{i,j\}$ is approximated by five circles~\cite{jiang2026vectorworld} whose centers are evenly spaced over a length $\hat\ell_{u,0}-\hat w_{u,0}$ along its longitudinal axis. Then $d_{ij}$ is the smallest distance between a circle center of vehicle $i$ and one of vehicle $j$. The threshold $\eta_{ij}=(\hat w_{i,0}+\hat w_{j,0})/\sqrt{3.8}+d_{\min}$ is the sum of the two circle radii, set as in~\cite{jiang2026vectorworld}, and a clearance $d_{\min}$. The corrected scene then replaces $\hat{\bm X}_0$ in~\eqref{eq:x0_velocity}, which gives the velocity for the Euler~step.

\section{Future-Replacement Credit Assignment\texorpdfstring{\\}{ }for Policy Optimization}
\label{sec:method_behaviour}

Given an initial scene generated by ACF or taken from a log, a policy pre-trained by BC rolls out all agents in closed loop. Since BC supervises individual actions and does not directly match the distribution of entire trajectories, we fine-tune this policy to maximize the expected pool reward. To separate the contributions to this single pool reward, we assign a credit to each evaluated action.

\subsection{Future-Replacement Credit}
\label{sec:fr}
\emph{Resimulation} could measure the effect of an agent's behavior from a given step onward. As in vine sampling~\cite{schulman2015trpo}, it returns to that step and simulates the rest of the rollout again. This would require additional rollouts for every action, which is computationally too expensive. FR instead changes only the statistics of the acting agent from that step onward and recomputes the reward (Fig.~\ref{fig:fr}).

\paragraph*{\textit{General replacement rule}}
Let $\bm c_i(g)$ be the vector of statistics of agent $i$ in rollout $g$. FR assumes that the reward depends on the pool only through additive agent-wise statistics and a known, possibly nonlinear, function $F$,
\begin{equation}
  \bm C_i=\sum_{g=1}^G\bm c_i(g),\qquad
  R(\mathcal P)=F(\bm C_1,\dots,\bm C_N),
  \label{eq:reward}
\end{equation}
where $F$ maps the summed statistics of all agents to the reward. To credit agent $i$'s action at step $s$ in rollout $g$, FR splits the statistics by observation time, $\bm c_i(g)=\bm c_i^{<s}(g)+\bm c_i^{\ge s}(g)$. The past statistics $\bm c_i^{<s}$ cover the observations before step $s$ and the future statistics $\bm c_i^{\ge s}$ those from step $s$ onward.

For $G\ge2$, FR keeps the past statistics and replaces the future statistics in rollout $g$ with their mean over the other rollouts,
\begin{equation}
  \tilde{\bm C}_i^{(g,s)}=\bm C_i+\frac{1}{G-1}\sum_{g'\ne g}\bm c_i^{\ge s}(g')-\bm c_i^{\ge s}(g).
  \label{eq:fr_stat}
\end{equation}
The other rollouts are sampled independently of the credited action, but they may have reached different situations by step $s$. The mean therefore only approximates what the agent would do on average in the situation of rollout $g$. As $G$ grows, the mean converges to the expected future statistics given the initial scene. These can differ from those given the history of rollout $g$. A larger pool therefore does not remove this approximation. With all other agents' statistics unchanged, the credit is the pool reward minus the reward after replacement,
\begin{equation}
  A_{g,i,s}=R(\mathcal P)-F(\dots,\tilde{\bm C}_i^{(g,s)},\dots).
  \label{eq:fr_general}
\end{equation}
FR thus only requires that the reward be a known function of additive agent-wise statistics. Besides histogram likelihoods, this form includes rewards based on pooled feature moments, such as the Fr\'echet distance between Gaussian fits. We evaluate FR on RMM and SG-RMM.

\paragraph*{\textit{Application to RMM and SG-RMM}}
RMM and SG-RMM have the form~\eqref{eq:reward}, with $\bm C_i$ collecting agent $i$'s histogram counts, so FR applies to both.
For a per-step feature such as speed, the future statistics are the bin counts from step $s$ onward (Fig.~\ref{fig:fr}(a)).
For a per-rollout feature such as collision, each agent contributes one observation per rollout, i.e., whether the event occurs. This observation is not a sum over time steps, so we adapt the split. Its future statistic is whether the event occurs from step $s$ onward, whatever happened before (Fig.~\ref{fig:fr}(b)). If the event has already occurred before step $s$ in the selected rollout, the observation is fixed and the event contributes no credit.

For both feature types, FR updates the histogram counts $C_{jk}$ and evaluates the full nonlinear reward on the modified pool statistics. The credit can be computed in closed form. Let $j$ be the histogram of feature $f$ that contains agent $i$'s observations. In RMM, this is the agent's own histogram. In SG-RMM, all agents share one histogram, in which only agent $i$'s counts change. For an event, the histogram has an event bin and a no-event bin, which count the observations with and without the event. Evaluating~\eqref{eq:fr_prob} with the replaced counts gives the bin probabilities $\tilde p_{jk}$, and~\eqref{eq:fr_like} then gives the likelihood $\tilde L_f$. Since $L_f$ is a product over histograms and only histogram $j$ changes, all other factors cancel in the ratio $\tilde L_f/L_f$, which gives
\begin{equation}
 \tilde L_f=L_f\prod_k\Bigl(\frac{\tilde p_{jk}}{p_{jk}}\Bigr)^{m_{jk}/M_f}. \label{eq:fr_delta}
\end{equation}
Summing the changes of the feature likelihoods with the weights in~\eqref{eq:meta} gives the credit,
\begin{equation}
 A_{g,i,s}=\sum_f \lambda_f\bigl(L_f-\tilde L_f\bigr).
 \label{eq:fr}
\end{equation}

\subsection{Policy Optimization with FR}
\label{sec:ppo}
During training, we compute the FR credits $A_{g,i,s}$ from $G$ closed-loop rollouts per scene. The scale of the credits depends on the pool size and on the affected bin probabilities. We therefore standardize them using their running mean $\mu_A$ and standard deviation $\sigma_A$. The standardized credit $\hat A_{g,i,s}=(A_{g,i,s}-\mu_A)/\sigma_A$ serves as the advantage in the PPO loss (Fig.~\ref{fig:fr}(c)).
To keep the policy close to logged behavior, we add the BC loss with weight $\lambda_{\mathrm{bc}}$ and minimize
\begin{equation}
  \mathcal{L}(\psi)=\mathcal{L}_{\mathrm{ppo}}(\psi)+\lambda_{\mathrm{bc}}\,\mathcal{L}_{\mathrm{bc}}(\psi).
  \label{eq:loss}
\end{equation}
No critic or entropy bonus is used.

\subsection{Computational Cost}
\label{sec:fr_cost}
A pool of $G$ rollouts with $n$ evaluated agents and $S$ steps contains $nGS$ evaluated actions, and each of them needs a credit. We compare FR with \emph{resimulation} by counting the policy and reward evaluations that each adds to those of the pool. Generating the pool itself takes $NGS$ policy evaluations, one for each of the $N$ agents at each step.

FR requires no additional policy evaluation and one reward evaluation per credit, i.e., $nGS$ in total. For RMM and SG-RMM, each evaluation is cheap because the closed form~\eqref{eq:fr_delta} updates only one histogram per feature, i.e., $\sum_f K_f$ bins. One backward pass over the steps, which accumulates the sums over rollouts, gives the replacement means for all evaluated actions.

In \emph{resimulation}, each new simulation from step $s$ is a branch. Because the other agents react, each branch must run the policy for all $N$ agents over the remaining $S-s$ steps. With $B$ branches per evaluated action, \emph{resimulation} therefore adds $BnNGS(S+1)/2$ per-agent policy evaluations and $BnGS$ evaluations of the pool reward.

\subsection{Gradient Estimate Analysis}
\label{sec:fr_theory}
We analyze how the policy-gradient estimate computed from credits relates to the gradient of the objective. First, Proposition~1 decomposes the bias of the estimate with FR credits into two terms, one from the effects of the credited action that remain after replacement and one from the actions of unevaluated agents. Second, for a linear reward, FR reduces to the acting agent's reward-to-go minus a leave-one-out baseline. Third, with all agents evaluated, MPO and RLOO estimate $G$ times the gradient of the single-rollout objective, whereas MLOO estimates the gradient for a pool of $G-1$ rollouts.

\paragraph*{\textit{Raw gradient estimate}}
We analyze the raw credits at the sampling policy, i.e., without standardization, clipping and the BC loss. We fix the initial scene, context $\mathcal C$, log and evaluated agents, and assume a differentiable policy with fixed support and a reward that depends on $\psi$ only through the rollouts. Let $\mathcal I$ index all actions $q=(g,i,s)$ in the pool and $\mathcal E\subseteq\mathcal I$ those of the evaluated agents. With $R=R(\mathcal P)$, the policy score of an action and, for $q\in\mathcal E$, the reward after replacement are
\begin{equation}
  \bm z_q=\nabla_\psi\log\pi_\psi(a^g_{i,s}\mid h^g_s,\mathcal C),
  \qquad \tilde R_q=R-A_{g,i,s}.
  \label{eq:fr_score}
\end{equation}
At $\pi_\psi=\pi_{\mathrm{old}}$, each ratio $\zeta_{g,i,s}$ equals one, lies inside the clipping interval and has the gradient $\bm z_q$. With the advantages replaced by fixed raw credits, the gradient of the PPO loss~\eqref{eq:ppo} over one pool is therefore $-\hat{\bm g}_{\mathrm{FR}}/|\mathcal E|$, where
\begin{equation*}
  \hat{\bm g}_{\mathrm{FR}}=\sum_{q\in\mathcal E}\bm z_q\,(R-\tilde R_q).
\end{equation*}
We analyze $\hat{\bm g}_{\mathrm{FR}}$ as an estimate of $\nabla_\psi J$.

\paragraph*{\textit{Sources of bias}}
The estimate differs from the policy gradient in two ways: it subtracts $\tilde R_q$ for each evaluated action, and it omits all other actions. To isolate the effect of the subtraction, we condition on $\mathcal H_q=(h^g_s,(\tau^{g'})_{g'\ne g})$, i.e., the history of rollout $g$ before step $s$ and all other rollouts. Since the rollouts are independent and the action probabilities sum to one, $\E[\bm z_q\mid\mathcal H_q]=0$.

\medskip\noindent\textbf{Proposition 1 (Bias of the raw FR gradient estimate).}
The bias with respect to the gradient of the objective is
\begin{align}
  \E[\hat{\bm g}_{\mathrm{FR}}]-\nabla_\psi J
  &=-\sum_{q\in\mathcal E}\E\bigl[\bm z_q\bigl(\tilde R_q-\E[\tilde R_q\mid\mathcal H_q]\bigr)\bigr] \notag\\
  &\quad-\sum_{q\in\mathcal I\setminus\mathcal E}\E[\bm z_q R].
  \label{eq:fr_bias}
\end{align}

\emph{Proof.}
Differentiating the joint probability of the pool gives $\nabla_\psi J=\sum_{q\in\mathcal I}\E[\bm z_q R]$. Subtracting this from $\E[\hat{\bm g}_{\mathrm{FR}}]$ and using $\E[\bm z_q\mid\mathcal H_q]=0$ gives the result. \hfill$\square$

The first sum vanishes if, given $\mathcal H_q$, the expected reward after replacement is the same for every action. It can be nonzero because the action can still affect $\tilde R_q$ in two ways. First, the action affects other agents' statistics. FR replaces only the acting agent's future statistics. If, for example, a lane change makes a following car brake or collide, the follower's statistics can still change $\tilde R_q$. Second, RMM computes speeds and accelerations by central differences~\cite{waymo2025metricscode}, so the acting agent's past statistics can depend on later positions.

The second sum accounts for the omitted actions. Unevaluated agents can affect the reward through their interactions with evaluated agents but receive no credit.

\paragraph*{\textit{Linear rewards}}
A linear reward relates FR to known estimators. If $F$ is linear in the statistics, i.e., $F=\sum_i\bm w_i^\top\bm C_i$, then~\eqref{eq:fr_stat} and~\eqref{eq:fr_general} give
\begin{equation*}
  A_{g,i,s}=\bm w_i^\top\Bigl(\bm c_i^{\ge s}(g)-\frac{1}{G-1}\sum_{g'\ne g}\bm c_i^{\ge s}(g')\Bigr),
\end{equation*}
i.e., agent $i$'s reward-to-go from step $s$ minus its mean over the other rollouts, a leave-one-out baseline~\cite{kool2019buy}. Moreover, for per-step features, $A_{g,i,0}-A_{g,i,s}$ contains only statistics from before step $s$ and from the other rollouts. If the past statistics are determined by $h^g_s$, this difference is determined by $\mathcal H_q$ and has zero expected product with $\bm z_q$. Using $A_{g,i,0}$ for every action of agent $i$ in rollout $g$ then leaves the expected raw gradient estimate unchanged. RMM is nonlinear, and its past statistics can depend on later positions, so this equality is not guaranteed for RMM.

\paragraph*{\textit{Rollout-level credits}}
The raw gradient estimates of MPO, RLOO and MLOO can be analyzed in the same way as that of FR. Let $J_m$ denote the objective for a pool of $m$ rollouts, and suppose that all agents are evaluated. A rollout-level credit $A_g$ multiplies the sum of the scores of rollout $g$. Any term that is independent of rollout $g$ has zero expected product with these scores. For MPO and RLOO, only $R_g$ therefore remains, which gives the expectation $G\nabla_\psi J_1$, i.e., the gradient of the single-rollout objective up to a factor. For MLOO, $R_{-g}$ drops out. Each remaining $R_{-g'}$ is paired with the scores of all $G-1$ rollouts of its pool, which gives the expectation $\nabla_\psi J_{G-1}$, the gradient of the objective for $G-1$ rollouts. FR targets the pool of $G$ rollouts but has the bias in Proposition~1. FR accepts this bias to obtain a more specific credit. A rollout-level credit also contains the effects of other agents and of earlier events, which add noise to the credit of an action. FR removes much of this noise, which can reduce the variance of the gradient estimate.

\section{Experimental Setup}
\label{sec:exp_setup}

Our experiments answer the following questions:
\begin{itemize}
\item \textbf{Q1}: How does ACF compare with other scene initializers in the realism of initial scenes and subsequent rollouts? \mbox{(Section~\ref{sec:exp_sg_baselines})}
\item \textbf{Q2}: What do the main components of ACF contribute? \mbox{(Section~\ref{sec:exp_sg_design})}
\item \textbf{Q3}: How does a policy fine-tuned with FR compare with BC and with state-of-the-art methods in realism? \mbox{(Sections~\ref{sec:exp_main} and~\ref{sec:exp_terms})}
\item \textbf{Q4}: How does policy performance change when we assign credit per rollout, per agent or per action? \mbox{(Section~\ref{sec:exp_credit})}
\item \textbf{Q5}: How closely does each credit track the change in RMM when we resample one agent's future? \mbox{(Section~\ref{sec:exp_fidelity})}
\item \textbf{Q6}: How does our scenario-generation simulator compare with published entries, and does the SG-RMM gain of FR fine-tuning over BC on logged scenes transfer to ACF-generated scenes? \mbox{(Section~\ref{sec:exp_sg_full})}
\end{itemize}

\subsection{Dataset}
\label{sec:protocol}
The Waymo Open Motion Dataset (WOMD)~\cite{ettinger2021womd} contains \num{486995} training scenes and about 44K validation and 44K test scenes.
Each scene is recorded at \SI{10}{Hz}, with \SI{1}{s} of history and \SI{8}{s} of future for up to 128 agents (vehicles, cyclists and pedestrians), together with a high-definition map.
We train our models on the training split and use two subsets of the validation split.

\emph{SD2048} contains 2048 scenes in the format used by Scenario Dreamer~\cite{rowe2025scenariodreamer} and VectorWorld~\cite{jiang2026vectorworld}. Each crop contains lane centerlines and up to 30 agents in a \SI{64}{m} square centered on the ego vehicle. Vehicles far from a lane are excluded. We follow this format to compare ACF with these baselines using their released weights, and to measure the effect of the initialization on subsequent rollouts. \emph{Random8192} contains 8192 randomly selected scenes with complete maps and all agents. We use these scenes to evaluate policy fine-tuning and our scenario-generation simulator.

\subsection{Metrics}
\label{sec:sg_protocol}
We assess closed-loop realism with the realism measures of the Waymo challenges~\cite{montali2023wosac,waymo2025simagentsleaderboard,waymo2025scenariogen}.
These measures compare the rollouts of a scene with its log in three groups of features. Each group score is the weighted mean of its feature likelihoods:
\begin{itemize}
\item \emph{Kinematic} (Kin.): linear speed, linear acceleration, angular speed and angular acceleration;
\item \emph{Interactive} (Int.): nearest-object distance, collision and time to collision;
\item \emph{Map-based} (Map): road-edge distance, off-road and traffic-light violation.
\end{itemize}
Collision and off-road each carry a weight of 0.25, nearest-object distance and time to collision each carry 0.10 and the remaining six features each carry 0.05.

For \emph{Sim Agents}, RMM forms a separate histogram for each feature and evaluated agent from 32 rollouts per scene. For \emph{Scenario Generation}, SG-RMM pools observations across agents for each feature. To compute SG-RMM in validation, we use two rollouts per scene: two from the logged initial scene or one from each of two generated initial scenes. The official test protocols specify 32 rollouts per scene. Because RMM and SG-RMM aggregate observations differently, their values are not directly comparable.

\begin{table*}[t]
\centering
\caption{Comparison with state-of-the-art scene initializers on \emph{SD2048}.}
\label{tab:sg_main}
\setlength{\tabcolsep}{1.5pt}
\footnotesize
\begin{tabular*}{\textwidth}{@{\extracolsep{\fill}}lccccccccccccc>{\columncolor{maincol}[2pt][0pt]}c@{}}
\toprule
 & & & \multicolumn{8}{c}{Initial scene} & \multicolumn{4}{c}{Closed loop} \\
\cmidrule(lr){4-11}\cmidrule(l){12-15}
Method & Param. & NFE & Coll.\ (\%) & Off-road (\%) & \hd{Near.\\Dist.} & \hd{Lat.\\Dev.} & \hd{Ang.\\Dev.} & Len. & Wid. & Speed & Kin. & Int. & Map & SG-RMM \\
\midrule
Logged initial scene & -- & -- & 0.07 & 0.76 & 0 & 0 & 0 & 0 & 0 & 0 & 0.5112 & 0.8034 & 0.8579 & 0.7641 \\
\midrule
Path Diffuser~\cite{lee2025pathdiffuser} & 0.9M & 10 & 27.12 & 2.32 & 0.419 & 1.078 & 0.378 & -- & -- & 1.000 & 0.4758 & 0.6579 & 0.8100 & 0.6747 \\
VectorWorld~\cite{jiang2026vectorworld}, mean flow & 648M & 6 & 12.15 & 5.46 & 0.271 & 0.864 & 0.328 & 0.395 & 0.154 & 0.266 & 0.4794 & 0.7109 & 0.8036 & 0.6970 \\
VectorWorld, flow & 667M & 96 & 8.03 & 5.11 & 0.129 & 0.257 & 0.404 & 0.482 & 0.137 & 0.717 & 0.4756 & 0.7378 & 0.7964 & 0.7059 \\
VectorWorld, diffusion & 667M & 200 & 4.66 & 2.62 & 0.060 & 0.102 & \textbf{0.093} & 0.403 & 0.173 & 0.352 & 0.4783 & 0.7560 & 0.8178 & 0.7221 \\
Scenario Dreamer~\cite{rowe2025scenariodreamer} & 647M & 200 & 5.55 & 2.53 & 0.084 & 0.141 & 0.142 & 0.558 & 0.300 & 0.157 & 0.4806 & 0.7574 & 0.8188 & 0.7236 \\
\midrule
ACF & 14.7M & 16 & \textbf{0.02} & \textbf{1.20} & \textbf{0.020} & \textbf{0.073} & 0.181 & \textbf{0.341} & \textbf{0.113} & \textbf{0.091} & \textbf{0.4891} & \textbf{0.7755} & \textbf{0.8311} & \textbf{0.7377} \\
\bottomrule
\end{tabular*}
\par\vspace{2pt}{\scriptsize\raggedright NFE: network evaluations per sampling attempt. Closed-loop scores are means over the two SMART checkpoints provided by CAT-K~\cite{zhang2025catk}. Path Diffuser generates no sizes; they are drawn from the empirical distribution~of~logged~sizes.\par}
\end{table*}

\subsection{Implementation Details}
\label{sec:impl}
\paragraph*{\textit{Policy}}
We use the SMART architecture~\cite{wu2024smart} in the configuration of CAT-K~\cite{zhang2025catk}.
At each \SI{0.5}{s} time step, each agent selects one of 2048 motion tokens for its type. The token determines the agent's next 5 states at \SI{10}{Hz}. In the \emph{Sim~Agents} task, a rollout of \SI{8}{s} uses $S=16$ tokens per agent.
A map encoder (3 layers) embeds tokenized polylines. An agent decoder (6 layers, width 128, 8 heads) alternates temporal attention over each agent's own token history, map-to-agent attention and agent-to-agent attention, with relative-pose embeddings.

\paragraph*{\textit{ACF}}
ACF generates the initial scene \SI{0.5}{s} after the log begins. Its map tokens are produced by the frozen map encoder of the BC policy. Its layers follow the agent decoder of the policy without the temporal attention, and its edges use the same relative-pose encoding.
The denoiser has 6 layers of width 256 and 14.7M trainable parameters. Each generated agent attends to the map tokens within \SI{30}{m}, to the other agents within \SI{60}{m} and to the ego vehicle at any distance. The map covers a disc of radius \SI{100}{m} around the ego vehicle.
The loss weights are $\lambda_{\mathrm{pos}}=16$, $\lambda_{\mathrm{head}}=0.05$ and $\lambda_{\mathrm{size}}=\lambda_{\mathrm{speed}}=1$, with $t_{\min}=0.05$.
ACF is trained for 16 epochs with the Muon optimizer~\cite{jordan2024muon}, a batch size of 128 and a learning rate of $5\times10^{-4}$ that decays to 5\% of this value on a cosine schedule.
Sampling takes 16 Euler steps, each preceded by 5 guidance steps with step size 0.25 and a clearance of $d_{\min}=\SI{1.0}{m}$. On an NVIDIA RTX 5090, training takes about 3.3 \mbox{GPU-hours} and sampling a scene about \SI{10}{ms}.
To provide one token of history, we extrapolate each generated agent's state backward by \SI{0.5}{s} at constant velocity. Rollouts from generated scenes start \SI{0.5}{s} earlier than in the \emph{Sim~Agents} task, so the policy generates 17 tokens per agent to reach \SI{9}{s}.

\paragraph*{\textit{BC}}
We train SMART by BC without label smoothing, using a batch size of 80 and an initial learning rate of $5\times10^{-4}$.
For BC and both stages of FR fine-tuning, we use Muon~\cite{jordan2024muon} for hidden linear layers and AdamW~\cite{loshchilov2019adamw} for the remaining trainable parameters.
\paragraph*{\textit{FR on logged scenes}}
We fine-tune the BC policy for 40K updates on logged initial scenes to obtain SMART-FR. For each scene, we sample $G=32$ rollouts from the full token distribution and compute FR credits using RMM.
Each policy update includes the BC loss on three logged training scenes. We estimate the mean $\mu_A$ and variance $\sigma_A^2$ of the credits using exponential moving averages with decay 0.9. We use $\lambda_{\mathrm{bc}}=0.03$, $\kappa=0.2$ and a constant learning rate of $2\times10^{-5}$.
We update only the attention layers of the agent decoder and the token head. The map encoder, as in CAT-K~\cite{zhang2025catk}, and all embeddings remain frozen.
\paragraph*{\textit{FR on generated scenes}}
Starting from SMART-FR, we train for the same number of updates on scenes generated in advance by ACF. We compute FR credits using SG-RMM with $G=2$ rollouts per scene.
Each update uses 24 generated scenes and the BC loss on three logged training scenes. We reduce $\lambda_{\mathrm{bc}}$ to 0.01 and retain the other optimization settings. We call the resulting policy ACF-SMART-FR.
\paragraph*{\textit{Evaluation and computational cost}}
On both logged and generated scenes, all our policies sample from the full token distribution at temperature one during evaluation.
On a single RTX 5090, BC training takes about 25 GPU-hours, followed by 9 GPU-hours of FR fine-tuning on logged scenes and 14 GPU-hours on generated scenes. One policy rollout takes about \SI{11}{ms} per scene.

\begin{figure*}[t]
\centering
\includegraphics[width=0.9\textwidth]{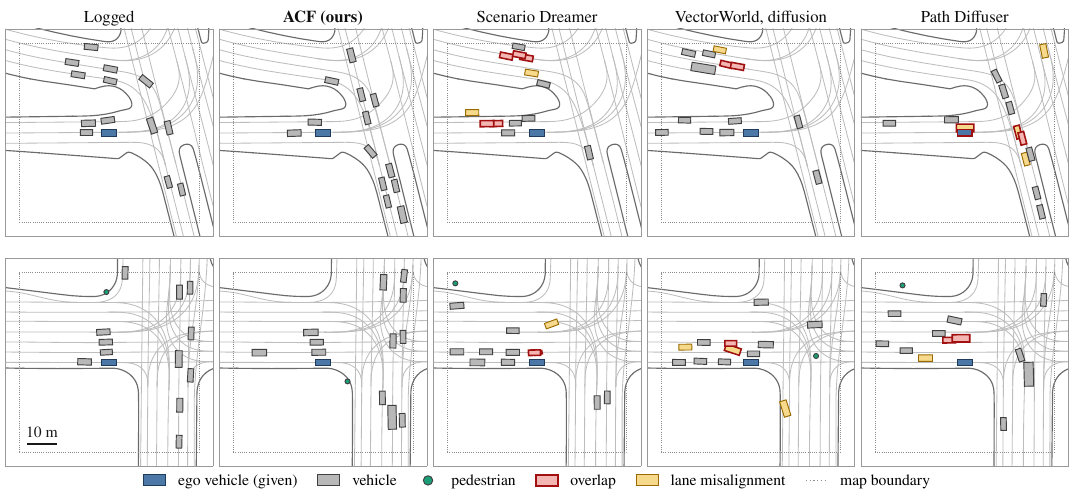}
\caption{\textbf{Initial scenes for two examples of \emph{SD2048}.} Dark lines are road edges and light lines are lane centerlines. The baselines produce vehicle overlaps and lane misalignment, which do not occur in the ACF-generated and logged scenes shown.}
\label{fig:qual_init}
\end{figure*}

\section{Results: Scene Initialization}
\label{sec:exp_scenegen}

\subsection{Baselines}
\label{sec:sg_tasks}
We compare ACF with three state-of-the-art generative models for scene initialization, using the same rollout policies for all.
Scenario Dreamer~\cite{rowe2025scenariodreamer} and VectorWorld~\cite{jiang2026vectorworld} generate a latent code of lanes and agents. We use the released weights and all three samplers of VectorWorld. For both models, we resample the scene until the number of agents of each type matches the log, which takes about two attempts per initial scene on average. \emph{SD2048} contains only scenes for which all samplers succeed within at most 64 attempts.
Path Diffuser~\cite{lee2025pathdiffuser} diffuses agent poses in the ego frame. Because it was released for another dataset, we retrain it on WOMD with its official code.
For this comparison, ACF is trained on the training scenes converted to the input format of \emph{SD2048}.

\subsection{Metrics}
\paragraph*{\textit{Initial-scene metrics}}

The collision rate (Coll.) is the percentage of vehicles that overlap another agent, and the off-road rate is the percentage of vehicles with a corner beyond a road edge. Both use the collision and off-road tests of the \emph{Sim Agents} task~\cite{waymo2025simagentsleaderboard}.
Following Scenario Dreamer~\cite{rowe2025scenariodreamer} and VectorWorld~\cite{jiang2026vectorworld}, we compute the Jensen--Shannon divergence between the generated and logged distributions of six further vehicle features, scaled as in these works. The features are the distance to the nearest vehicle (Near.\ Dist.), the lateral and angular deviations from the lane centerline (Lat.\ Dev., Ang.\ Dev.), the length (Len.), the width (Wid.) and the speed.

\paragraph*{\textit{Closed-loop metric}}
To isolate the effect of the initial scene on the rollouts, we use the two SMART~\cite{wu2024smart} checkpoints provided by CAT-K~\cite{zhang2025catk} for every initializer: CAT-K's BC checkpoint and the checkpoint fine-tuned from it in closed loop. Both were trained only on logged initial scenes. We compute SG-RMM for each policy separately using two rollouts per scene and average the two scores.

\begin{table*}[!t]
\centering
\caption{Ablation of ACF on \emph{SD2048}, evaluated as in Table~\ref{tab:sg_main}.}
\label{tab:sg_ablation}
\setlength{\tabcolsep}{2.5pt}
\footnotesize
\begin{tabular*}{\textwidth}{@{\extracolsep{\fill}}lccccccccccc>{\columncolor{maincol}[2pt][0pt]}c@{}}
\toprule
 & \multicolumn{8}{c}{Initial scene} & \multicolumn{4}{c}{Closed loop} \\
\cmidrule(lr){2-9}\cmidrule(l){10-13}
Variant & Coll.\ (\%) & Off-road (\%) & Near.\ Dist. & Lat.\ Dev. & Ang.\ Dev. & Len. & Wid. & Speed & Kin. & Int. & Map & SG-RMM \\
\midrule
w/o agent-centric edges & 0.04 & 8.08 & 0.049 & 0.273 & 1.007 & 0.426 & 0.173 & 0.107 & 0.4865 & 0.7712 & 0.7779 & 0.7166 \\
w/o ego edges & 0.02 & 3.47 & 0.116 & 0.063 & 0.177 & 0.352 & 0.184 & 0.116 & 0.4866 & 0.7742 & 0.8116 & 0.7298 \\
w/o noise matching & 0.03 & 1.44 & 0.025 & 0.032 & 0.295 & 0.589 & 0.404 & 0.131 & 0.4880 & 0.7729 & 0.8309 & 0.7362 \\
w/o $L_1$ position loss & 0.05 & 2.16 & 0.087 & 0.632 & 0.294 & \textbf{0.308} & 0.129 & 0.091 & 0.4878 & 0.7643 & 0.8270 & 0.7310 \\
w/o part weights & \textbf{0.01} & 1.53 & 0.026 & \textbf{0.031} & \textbf{0.101} & 0.332 & 0.140 & \textbf{0.085} & 0.4889 & 0.7710 & \textbf{0.8322} & 0.7360 \\
w/o collision guidance & 5.03 & \textbf{0.97} & 0.077 & 0.090 & 0.173 & 0.354 & \textbf{0.111} & 0.089 & \textbf{0.4891} & 0.7605 & 0.8316 & 0.7311 \\
\midrule
ACF & 0.02 & 1.20 & \textbf{0.020} & 0.073 & 0.181 & 0.341 & 0.113 & 0.091 & \textbf{0.4891} & \textbf{0.7755} & 0.8311 & \textbf{0.7377} \\
\midrule
\multicolumn{13}{@{}l}{\emph{Correction after sampling, without guidance}} \\
ACF & 0.02 & 1.33 & 0.037 & 0.060 & 0.163 & 0.354 & 0.111 & 0.089 & 0.4891 & 0.7749 & 0.8308 & 0.7373 \\
Path Diffuser~\cite{lee2025pathdiffuser} & 0.06 & 2.86 & 0.176 & 0.999 & 0.379 & -- & -- & 1.000 & 0.4761 & 0.7341 & 0.8093 & 0.7088 \\
VectorWorld~\cite{jiang2026vectorworld}, mean flow & 0.04 & 6.07 & 0.160 & 0.850 & 0.336 & 0.395 & 0.154 & 0.266 & 0.4795 & 0.7470 & 0.8020 & 0.7128 \\
VectorWorld, flow & 0.13 & 5.54 & 0.076 & 0.296 & 0.408 & 0.482 & 0.137 & 0.717 & 0.4757 & 0.7586 & 0.7956 & 0.7150 \\
VectorWorld, diffusion & 0.04 & 2.91 & 0.062 & 0.116 & 0.099 & 0.403 & 0.173 & 0.352 & 0.4783 & 0.7675 & 0.8174 & 0.7271 \\
Scenario Dreamer~\cite{rowe2025scenariodreamer} & 0.01 & 2.89 & 0.054 & 0.158 & 0.144 & 0.558 & 0.300 & 0.157 & 0.4807 & 0.7726 & 0.8185 & 0.7303 \\
\bottomrule
\end{tabular*}
\par\vspace{2pt}{\scriptsize\raggedright Bold marks the best value among the ACF variants in the upper part.\par}
\end{table*}
\subsection{Quantitative Results}
\label{sec:exp_sg_baselines}

\paragraph*{\textit{Initial scenes before rollout}}
ACF has the lowest initial collision and off-road rates of all initializers (Table~\ref{tab:sg_main}).
Only 0.02\% of its vehicles start in collision with another agent, compared with 4.7\% to 27\% for the baselines. Its off-road rate is 1.2\%, compared with 2.3\% for Path Diffuser~\cite{lee2025pathdiffuser}, the best baseline in this respect.
ACF has the lowest reported divergence for five of the six features. For the angular deviation from the lane, Scenario Dreamer~\cite{rowe2025scenariodreamer} and VectorWorld~\cite{jiang2026vectorworld} with its diffusion sampler have lower divergence. The latter uses about 45 times as many parameters and 12.5 times as many network evaluations per sampling attempt as ACF.

Among the VectorWorld~\cite{jiang2026vectorworld} samplers, diffusion uses the most network evaluations and yields the lowest initial collision and off-road rates. Path Diffuser~\cite{lee2025pathdiffuser} operates directly on physical states yet has the highest collision rate. Because the initializers differ in representation, model size and sampling procedure, this comparison alone cannot separate the roles of relative geometry and collision guidance.

\paragraph*{\textit{Closed-loop comparison}}
ACF also achieves the highest SG-RMM among the initializers (0.7377), compared with 0.7236 for Scenario Dreamer~\cite{rowe2025scenariodreamer}, the strongest baseline in Table~\ref{tab:sg_main}.
Consistent with its many initial overlaps, Path Diffuser~\cite{lee2025pathdiffuser} has its largest gap in the interactive score, which includes collisions.

\subsection{Qualitative Results}
In both examples of Fig.~\ref{fig:qual_init}, Scenario Dreamer~\cite{rowe2025scenariodreamer}, VectorWorld~\cite{jiang2026vectorworld} and Path Diffuser~\cite{lee2025pathdiffuser} each produce vehicle overlaps (red) and lateral or angular lane misalignment (amber). Neither occurs in the ACF-generated or logged scenes shown. The baseline layouts appear plausible overall despite these local placement errors.

\subsection{Ablation Study}
\label{sec:exp_sg_design}

\begin{table*}[t]
\centering
\caption{2025 Waymo \emph{Sim Agents} test leaderboard~\cite{waymo2025simagentsleaderboard}.}
\label{tab:test}
\setlength{\tabcolsep}{2pt}
\footnotesize
\begin{tabular*}{\textwidth}{@{\extracolsep{\fill}}lccccccccccccc>{\columncolor{maincol}[2pt][0pt]}c@{}}
\toprule
 & & \multicolumn{4}{c}{Kinematic} & \multicolumn{3}{c}{Interactive} & \multicolumn{2}{c}{Map-based} & & & & \multicolumn{1}{c}{} \\
\cmidrule(lr){3-6}\cmidrule(lr){7-9}\cmidrule(lr){10-11}
Method & minADE (m) & \hd{Lin.\\speed} & \hd{Lin.\\acc.} & \hd{Ang.\\speed} & \hd{Ang.\\acc.} & \hd{Near.\\object} & Coll. & \hd{Time to\\collision} & \hd{Road\\edge} & \hd{Off-\\road} & Kin. & Int. & Map & RMM \\
\midrule
SMART-topk32~\cite{wu2024smart} & 1.3931 & 0.3719 & 0.3984 & 0.5156 & 0.6557 & 0.3877 & 0.9693 & 0.8290 & 0.6757 & 0.9501 & 0.4854 & 0.8089 & 0.9153 & 0.7814 \\
SMART-tiny-CLSFT~\cite{zhang2025catk} & 1.3065 & 0.3868 & 0.4066 & 0.5203 & 0.6588 & \textbf{0.3922} & 0.9702 & 0.8302 & 0.6814 & 0.9524 & 0.4931 & 0.8106 & 0.9177 & 0.7846 \\
TrajTok~\cite{zhang2025trajtok} & 1.3179 & 0.3823 & 0.3988 & 0.5194 & 0.6542 & 0.3921 & 0.9742 & 0.8246 & \textbf{0.6845} & 0.9555 & 0.4887 & 0.8116 & \textbf{0.9207} & 0.7852 \\
SMART-tiny-RLFTSim~\cite{ahmadi2026rlftsim} & 1.3252 & 0.3838 & 0.4069 & 0.5206 & 0.6595 & 0.3887 & 0.9760 & 0.8292 & 0.6787 & 0.9536 & 0.4927 & 0.8129 & 0.9183 & 0.7857 \\
SMART-R1~\cite{pei2026smartr1} & 1.2885 & 0.3867 & 0.4078 & 0.5215 & 0.6614 & 0.3917 & 0.9709 & 0.8303 & 0.6820 & 0.9554 & 0.4944 & 0.8110 & 0.9201 & 0.7858 \\
SMART-tiny-DecompGAIL~\cite{guo2025decompgail} & 1.4209 & 0.3788 & 0.4084 & 0.5193 & 0.6610 & 0.3917 & 0.9790 & 0.8292 & 0.6782 & 0.9531 & 0.4919 & 0.8152 & 0.9176 & 0.7864 \\
Flow-ERD~\cite{hwang2026flowerd} & \textbf{1.2725} & \textbf{0.3895} & \textbf{0.4304} & \textbf{0.5261} & \textbf{0.6789} & 0.3915 & 0.9723 & 0.8295 & 0.6836 & 0.9534 & \textbf{0.5062} & 0.8115 & 0.9188 & 0.7880 \\
\midrule
SMART-FR (ours) & 1.3405 & 0.3848 & 0.4145 & 0.5246 & 0.6666 & 0.3921 & \textbf{0.9802} & \textbf{0.8306} & 0.6828 & \textbf{0.9556} & 0.4976 & \textbf{0.8162} & 0.9203 & \textbf{0.7890} \\
\bottomrule
\end{tabular*}
\par\vspace{2pt}{\scriptsize\raggedright minADE: minimum average displacement error over the 32 rollouts (lower is better). Traffic-light violation is included in the map-based score and RMM.\par}
\end{table*}
\paragraph*{\textit{Agent-centric and ego edges}}
Replacing the agent-centric edges with ego-frame poses as node features causes the largest SG-RMM drop, from 0.7377 to 0.7166 (Table~\ref{tab:sg_ablation}). The off-road rate rises from 1.20\% to 8.08\%, and the divergence of the angular deviation rises from 0.181 to 1.007, possibly because the network must then infer a vehicle's pose relative to its lane from small differences between large coordinates.
The ego edges also contribute. Without them, the off-road rate rises to 3.47\% and SG-RMM falls to 0.7298, mainly through the map-based score.

\paragraph*{\textit{Noise matching and loss}}
Without noise matching, noise samples are paired with agents at random. Similar noisy states can then have substantially different clean states. The network likely averages over these clean states: the divergence of the width rises from 0.113 to 0.404. The effect on SG-RMM is small, possibly because the metric does not score vehicle sizes directly.
For the loss~\eqref{eq:flow_loss}, the distance used for the position matters most. Replacing the $L_1$ distance with the squared Euclidean distance lowers SG-RMM to 0.7310 and raises the divergence of the lateral deviation from 0.073 to 0.632. This is consistent with the squared distance targeting the mean of the possible positions, which can lie between two lanes. The weights $\lambda_k$ have a smaller effect. Setting them all to one lowers SG-RMM to 0.7360, mainly through the interactive score, although the divergences of the lateral and angular deviations fall.

\paragraph*{\textit{Collision guidance}}
Collision guidance separates overlapping vehicles at every sampling step and thus lowers the initial collision rate from 5.03\% to 0.02\%. It also lowers the divergence of the nearest-vehicle distance. However, it slightly raises the off-road rate, from 0.97\% to 1.20\%, possibly because the penalty considers only pairs of vehicles and not the road edge.
In the rollouts, guidance raises the interactive score from 0.7605 to 0.7755 and SG-RMM from 0.7311 to 0.7377. Even without guidance, the SG-RMM of ACF remains above that of every baseline in Table~\ref{tab:sg_main}. To test whether the timing of the corrections matters, we apply all correction steps after sampling without guidance. This gives the same initial collision rate of 0.02\% and a similar SG-RMM (0.7373 versus 0.7377), but the nearest-vehicle distance diverges more from the log (0.037 versus 0.020). With the same correction applied after sampling, the baselines reach initial collision rates of at most 0.13\%, but their SG-RMM remains below that of ACF, at 0.7303 for the highest.

\section{Results: Policy Fine-Tuning on Logged Scenes}
\label{sec:exp_behaviour}

\subsection{Baselines}
On the Waymo \emph{Sim Agents} test set, we compare SMART-FR with the state-of-the-art methods on the leaderboard~\cite{waymo2025simagentsleaderboard} (Table~\ref{tab:test}). SMART~\cite{wu2024smart} (SMART-topk32) and TrajTok~\cite{zhang2025trajtok} are trained by BC. \mbox{CAT-K}~\cite{zhang2025catk} (SMART-tiny-CLSFT), DecompGAIL~\cite{guo2025decompgail}, SMART-R1~\cite{pei2026smartr1} and RLFTSim~\cite{ahmadi2026rlftsim} fine-tune SMART as discussed in Section~\ref{sec:learned_simulation}, and Flow-ERD~\cite{hwang2026flowerd} is a flow-matching model.

\subsection{Quantitative Results}
\label{sec:exp_main}
SMART-FR achieves the highest RMM among the official test leaderboard entries listed in Table~\ref{tab:test}~\cite{waymo2025simagentsleaderboard}.
Relative to Flow-ERD~\cite{hwang2026flowerd}, the next highest entry, SMART-FR gains 0.0079 in collision likelihood. SMART-FR also has the highest off-road and time-to-collision likelihoods.

Flow-ERD leads on all four kinematic features. This is likely because Flow-ERD samples continuous actions and executes them with a kinematic model for each agent type. In contrast, SMART-FR selects from a fixed set of motion tokens, which limits how closely it can match speeds and accelerations.
SMART-FR ranks second on the map-based score behind TrajTok~\cite{zhang2025trajtok}, which has the highest road-edge distance likelihood.
SMART-FR has the third-highest minADE among the listed entries. Lower minADE indicates a closer match to the logged future in the best rollout, whereas RMM evaluates the logged features under distributions estimated from the whole pool.

\begin{figure}[t]
\centering
\resizebox{\columnwidth}{!}{%
\begin{tikzpicture}[x=1bp,y=1bp,every node/.style={inner sep=0pt,font=\fontsize{8.3}{9}\selectfont}]
\definecolor{termred}{HTML}{C04539}
\definecolor{termgold}{HTML}{B47A15}
\node[font=\fontsize{8.75}{9.5}\selectfont] at (115,121.5) {Likelihood change (pp)};
\node[font=\fontsize{8.75}{9.5}\selectfont] at (222,121.5) {Share of RMM gain (\%)};
\foreach \x/\tick in {81.769425/0,114.328986/0.5,146.888547/1.0,172.348437/0,199.063340/20,225.778243/40,252.493146/60}{
  \draw[black!14,line width=.4bp] (\x,0) -- (\x,110);
  \node[below] at (\x,-3) {\tick};
}
\foreach \i/\feature/\leftend/\rightend in {
0/Collision/151.779691/244.648746,
1/Off-road/115.926248/207.622533,
2/Angular acceleration/120.202832/180.286551,
3/Linear acceleration/118.306502/179.894879,
4/Angular speed/105.409215/177.231047,
5/Linear speed/94.984032/175.077809,
6/Traffic-light violation/89.953556/174.038804,
7/Time to collision/83.868140/173.215383,
8/Road-edge distance/85.304619/173.078603,
9/Nearest-object distance/80.840025/171.964517}{
  \pgfmathsetmacro{\y}{104.5-11*\i}
  \node[anchor=east] at (69,\y) {\ifnum\i<2\bfseries\fi\feature};
  \foreach \x/\endpoint in {81.769425/\leftend,172.348437/\rightend}{
    \ifnum\i<2
      \ifnum\i=0\def\tone{termred}\else\def\tone{termgold}\fi
      \filldraw[fill=\tone!38,draw=\tone,line width=.55bp] (\x,\y-3.9) rectangle (\endpoint,\y+3.9);
    \else
      \fill[black!30] (\x,\y-3.9) rectangle (\endpoint,\y+3.9);
    \fi
  }
}
\draw[black,line width=.4bp] (150.630,104.5) -- (152.929,104.5) (150.630,102.9) -- (150.630,106.1) (152.929,102.9) -- (152.929,106.1);
\draw[black,line width=.4bp] (243.461,104.5) -- (245.836,104.5) (243.461,102.9) -- (243.461,106.1) (245.836,102.9) -- (245.836,106.1);
\draw[black,line width=.4bp] (113.154,93.5) -- (118.699,93.5) (113.154,91.9) -- (113.154,95.1) (118.699,91.9) -- (118.699,95.1);
\draw[black,line width=.4bp] (204.759,93.5) -- (210.486,93.5) (204.759,91.9) -- (204.759,95.1) (210.486,91.9) -- (210.486,95.1);
\draw[black,line width=.4bp] (118.713,82.5) -- (121.693,82.5) (118.713,80.9) -- (118.713,84.1) (121.693,80.9) -- (121.693,84.1);
\draw[black,line width=.4bp] (179.979,82.5) -- (180.594,82.5) (179.979,80.9) -- (179.979,84.1) (180.594,80.9) -- (180.594,84.1);
\draw[black,line width=.4bp] (117.327,71.5) -- (119.286,71.5) (117.327,69.9) -- (117.327,73.1) (119.286,69.9) -- (119.286,73.1);
\draw[black,line width=.4bp] (179.693,71.5) -- (180.097,71.5) (179.693,69.9) -- (179.693,73.1) (180.097,69.9) -- (180.097,73.1);
\draw[black,line width=.4bp] (104.308,60.5) -- (106.510,60.5) (104.308,58.9) -- (104.308,62.1) (106.510,58.9) -- (106.510,62.1);
\draw[black,line width=.4bp] (177.004,60.5) -- (177.458,60.5) (177.004,58.9) -- (177.004,62.1) (177.458,58.9) -- (177.458,62.1);
\draw[black,line width=.4bp] (89.749,49.5) -- (100.219,49.5) (89.749,47.9) -- (89.749,51.1) (100.219,47.9) -- (100.219,51.1);
\draw[black,line width=.4bp] (173.997,49.5) -- (176.159,49.5) (173.997,47.9) -- (173.997,51.1) (176.159,47.9) -- (176.159,51.1);
\draw[black,line width=.4bp] (88.116,38.5) -- (91.791,38.5) (88.116,36.9) -- (88.116,40.1) (91.791,36.9) -- (91.791,40.1);
\draw[black,line width=.4bp] (173.659,38.5) -- (174.418,38.5) (173.659,36.9) -- (173.659,40.1) (174.418,36.9) -- (174.418,40.1);
\draw[black,line width=.4bp] (82.936,27.5) -- (84.800,27.5) (82.936,25.9) -- (82.936,29.1) (84.800,25.9) -- (84.800,29.1);
\draw[black,line width=.4bp] (172.830,27.5) -- (173.600,27.5) (172.830,25.9) -- (172.830,29.1) (173.600,25.9) -- (173.600,29.1);
\draw[black,line width=.4bp] (84.862,16.5) -- (85.747,16.5) (84.862,14.9) -- (84.862,18.1) (85.747,14.9) -- (85.747,18.1);
\draw[black,line width=.4bp] (172.987,16.5) -- (173.170,16.5) (172.987,14.9) -- (172.987,18.1) (173.170,14.9) -- (173.170,18.1);
\draw[black,line width=.4bp] (80.055,5.5) -- (81.625,5.5) (80.055,3.9) -- (80.055,7.1) (81.625,3.9) -- (81.625,7.1);
\draw[black,line width=.4bp] (171.640,5.5) -- (172.289,5.5) (171.640,3.9) -- (171.640,7.1) (172.289,3.9) -- (172.289,7.1);
\foreach \x in {81.769425,172.348437} \draw[black!70,line width=.45bp] (\x,0) -- (\x,110);
\draw[black!70,line width=.45bp] (73,0)--(159,0) (168,0)--(265,0);
\node[anchor=east,font=\fontsize{8.2}{9}\selectfont] at (150,104.5) {$+1.08$};
\node[anchor=east,font=\fontsize{8.2}{9}\selectfont] at (112.5,93.5) {$+0.52$};
\node[anchor=west,fill=white,inner sep=1bp] at (247.5,104.5) {54\%};
\node[anchor=west,fill=white,inner sep=1bp] at (212.2,93.5) {26\%};
\node[anchor=west,font=\fontsize{8.2}{9}\selectfont] at (84,5.5) {$-0.01$};
\node[anchor=west,font=\fontsize{8.2}{9}\selectfont] at (175,5.5) {$-0.3$\%};
\end{tikzpicture}}
\caption{\textbf{RMM gain of FR over BC on \emph{Random8192}, averaged over three training seeds.} Left: change in each feature's likelihood in percentage points (pp). Right: its weighted change as a share of the total RMM gain of 0.00497. Error bars show the standard deviation across seeds.}
\label{fig:terms}
\end{figure}
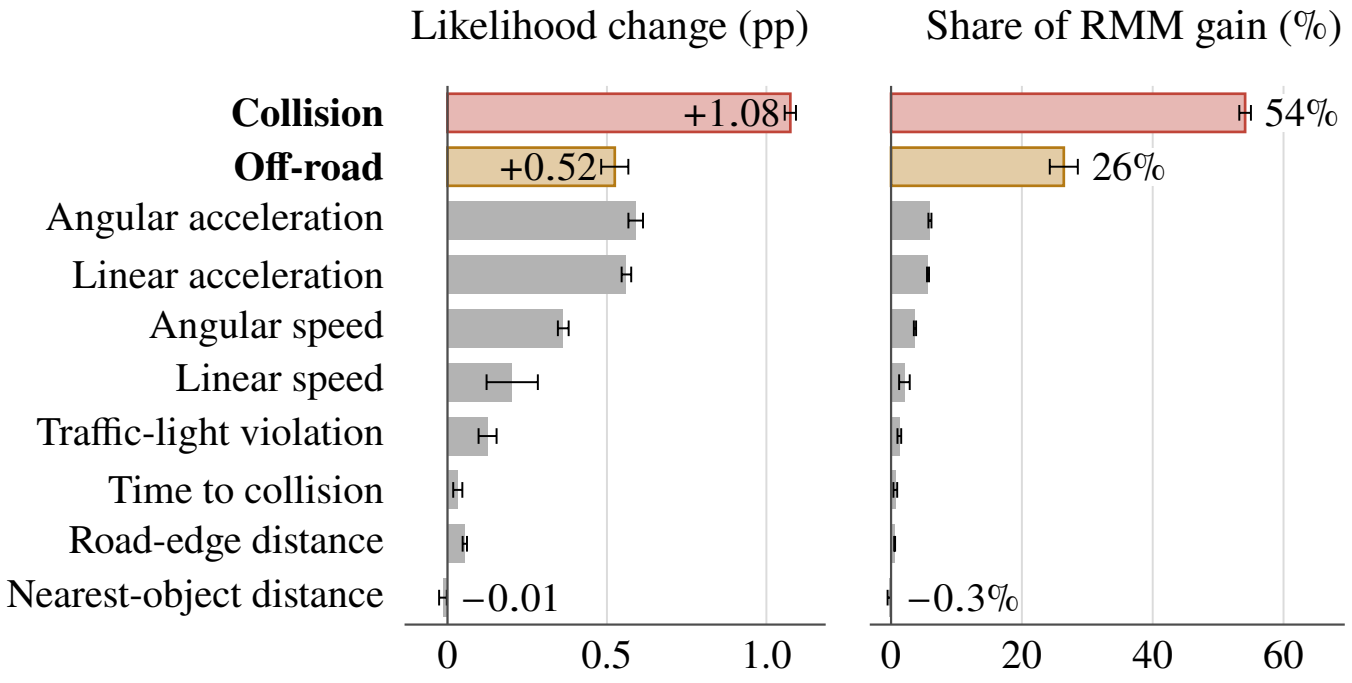
\subsection{Feature Contributions to the RMM Gain}
\label{sec:exp_terms}
On \emph{Random8192}, collision and off-road account for 54\% and 26\% of FR's mean RMM gain over BC across three training seeds (Fig.~\ref{fig:terms}). Both carry the largest feature weight (0.25), so off-road contributes more than angular acceleration despite a smaller increase in likelihood. Only the likelihood of nearest-object distance decreases. One possible reason is that the larger weight on collision (0.25 versus 0.10) favors matching the logged collision outcomes over matching the logged distances.

\begin{figure}[t]
\centering
\includegraphics[width=\columnwidth]{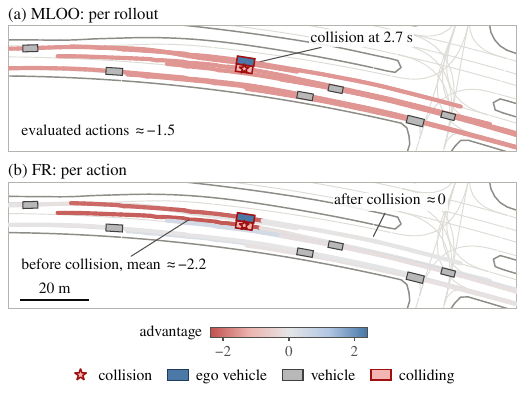}
\caption{\textbf{Advantages for a collision in a SMART-FR rollout.} Boxes show the eight evaluated vehicles at the collision (star). Colors show the advantage of each action under (a) MLOO~\cite{ahmadi2026rlftsim} and (b) FR. Both credits are standardized over 64 scenes with 32 rollouts each.}
\label{fig:credit_example}
\end{figure}
\begin{figure*}[t]
\centering
\includegraphics[width=\textwidth]{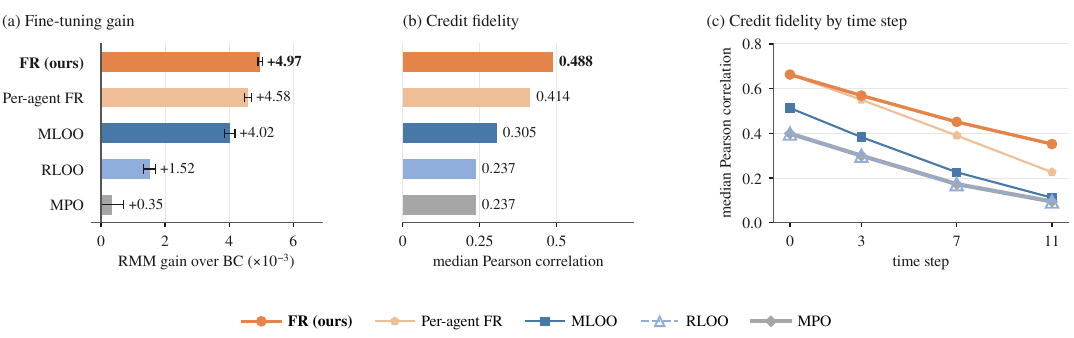}
\caption{\textbf{Learning signals and credit fidelity on \emph{Random8192}.} (a) Mean RMM gain from fine-tuning the same BC policy, with the standard deviation across three training seeds. (b), (c) Credit fidelity, measured by the median within-scene Pearson correlation between each credit and the branch effect (Section~\ref{sec:exp_fidelity}), (b) over the four sampled time steps and (c) by time step. In (c), the MPO and RLOO curves coincide.}
\label{fig:signals}
\end{figure*}
\subsection{Qualitative Results}
Fig.~\ref{fig:credit_example} compares the advantages of FR and MLOO for a collision in one SMART-FR rollout on \emph{Random8192}.
Here, MLOO gives every evaluated action of the rollout the same negative advantage, including the actions of vehicles unrelated to the collision.
FR replaces one agent's future statistics at a time. In (b), only the actions of the two colliding vehicles have clearly negative advantages, on average about $-2.2$ under FR versus $-1.5$ under MLOO in (a). After the collision, the plotted FR advantages are near zero.

\subsection{Learning Signals and Credit Fidelity}
\label{sec:exp_credit}
\label{sec:credit_baselines}
\label{sec:exp_fidelity}
\paragraph*{\textit{Fine-tuning gain}}
We fine-tune the same BC policy separately with each of five learning signals, using the same loss, the same settings and three training seeds per signal. MPO, RLOO and MLOO assign one credit per rollout, and FR assigns one to each evaluated action. Per-agent FR reuses each agent's first FR credit throughout the rollout, which tests whether updating credit at each time step matters.

Averaged over the three seeds, FR improves RMM by 0.00497 over BC (Fig.~\ref{fig:signals}(a)). FR exceeds every rollout-level signal in each seed. MLOO, the strongest rollout-level signal, recovers 81\% of FR's mean gain and Per-agent FR recovers 92\%. Refining the credit to the agent level thus already captures most of the gain, and updating it at each time step contributes the remaining 8\%. These gains can be interpreted in light of Section~\ref{sec:fr_theory}. In that analysis, MLOO targets a pool of $G-1$ rollouts, whereas MPO and RLOO target a single rollout. For a linear reward whose past statistics are determined by the history, FR and Per-agent FR have the same expected raw gradient estimate, which need not hold for RMM.

\paragraph*{\textit{Credit fidelity}}
Similar gains may hide differences in credit fidelity, i.e., how closely a credit tracks the change in RMM when one agent's future is resampled. We compute all five credits on the same 32 rollouts of each scene in \emph{Random8192}. A case is an evaluated agent, a rollout and a time step $s\in\{0,3,7,11\}$. We draw evaluated agents and their rollouts at random, which gives \num{262096} cases. For each case, we start eight branches from the same history and resample the agent's actions from $s$ onward. The other agents can react to the selected agent from the next time step onward.

We score each branch $b$ by replacing, in the selected rollout, the statistics of all evaluated agents with those of the branch. The other 31 rollouts of the pool stay unchanged. Denoting the reward of the resulting pool by $R^{(b)}$, we define the branch effect as
\begin{equation}
 \Delta=R(\mathcal P)-\frac{1}{8}\sum_{b=1}^{8}R^{(b)}.
 \label{eq:fr_branch}
\end{equation}
It is the original pool reward minus the mean reward after resampling the agent's future, including the other agents' reactions. Unlike FR, the branch effect averages rewards over branches from the same history. Because resampling extends beyond $s$, it does not isolate the action at $s$. The branch effect also differs across the agents of a rollout, whereas a rollout-level credit is the same for all of them, which limits its correlation. A few cases with extreme branch effects could dominate a correlation computed over all cases. We therefore compute the Pearson correlation~\cite{pearson1895note} between each credit and the branch effect within each scene and report the median across scenes, so that every scene counts equally.

FR has the highest median correlation, 0.488 versus 0.414 for Per-agent FR (Fig.~\ref{fig:signals}(b)). The two FR variants give identical credits at $s=0$, but the gap between their median correlations grows with the time step (Fig.~\ref{fig:signals}(c)). At $s=11$, the median correlation is 0.35 for FR and 0.23 for Per-agent FR, possibly because FR preserves the agent's past statistics whereas Per-agent FR reuses the credit computed at the first step.

FR has both the highest credit fidelity and the highest mean RMM gain (Fig.~\ref{fig:signals}(a) and (b)). However, fidelity alone does not determine the gain. Per-agent FR recovers 92\% of FR's mean gain despite its lower credit fidelity, and MPO and RLOO have identical credit fidelity but yield different gains. Their within-scene correlations are identical because RLOO centers the MPO credits within each scene and scales them by $G/(G-1)$. The MPO credits thus also carry the differences between scene means. Both signals have the same expected raw gradient estimate (Section~\ref{sec:fr_theory}). These differences may thus add variance without changing the expected gradient, which may explain MPO's lower gain.

\section{Results: Scenario Generation}
\label{sec:exp_sg_full}

We now combine ACF with the fine-tuned policies and test whether SMART-FR's SG-RMM gain over BC on logged scenes transfers to ACF-generated scenes. In the Waymo \emph{Scenario Generation} task~\cite{waymo2025scenariogen}, ACF initializes all non-ego agents given the map, agent counts by type and the ego state at the initial time. The policy then rolls out all agents in closed loop. Unlike the \emph{SD2048} crops, these scenes include all map element types and vehicles far from lanes, most of which are nearly stationary.

\begin{figure*}[t]
\centering
\includegraphics[width=\textwidth]{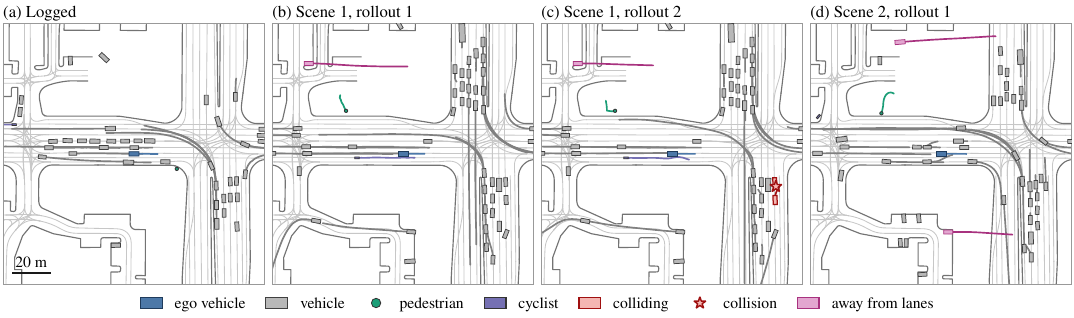}
\caption{\textbf{Our scenario-generation simulator on a validation scene.} Boxes show the agents at \SI{0.5}{s}, and lines show their motion until \SI{9}{s}. (a) Log of a busy intersection with many queued and turning vehicles. (b)--(d) Rollouts of ACF-SMART-FR from ACF-generated scenes. Panels (b) and (c) start from the same initial scene. Most vehicles follow the lanes, but some collide or drive away from the lanes.}
\label{fig:simulator}
\end{figure*}

\begin{table}[t]
\centering
\caption{2025 Waymo \emph{Scenario Generation} test set~\cite{waymo2025scenariogen}.}
\label{tab:sg_test}
\setlength{\tabcolsep}{3pt}
\footnotesize
\begin{tabular*}{\columnwidth}{@{\extracolsep{\fill}}lccc>{\columncolor{maincol}[2pt][0pt]}c@{}}
\toprule
Method & Kin. & Int. & Map & SG-RMM \\
\midrule
UniTSG~\cite{xu2025unitsg}$^{\ast}$ & 0.5415 & 0.7378 & 0.6288 & 0.6604 \\
SimFormer~\cite{wang2025simformer}$^{\ast}$ & \textbf{0.5416} & \textbf{0.7417} & \textbf{0.6293} & \textbf{0.6623} \\
\midrule
infgen-full-large~\cite{peng2025scenestreamer} & 0.5044 & 0.6774 & 0.5638 & 0.6030 \\
OffReg-IDM~\cite{fauth2025shred} & 0.4815 & 0.7197 & 0.5668 & 0.6185 \\
ACF-SMART-FR (ours) & \textbf{0.5271} & \textbf{0.7443} & \textbf{0.6120} & \textbf{0.6546} \\
\bottomrule
\end{tabular*}
\par\vspace{2pt}{\scriptsize\raggedright $^{\ast}$Methods that generate complete trajectories without closed-loop updates. Bold marks the best score within each group.\par}
\end{table}

\begin{table}[t]
\centering
\caption{Policy and initialization ablation on \emph{Random8192}.}
\label{tab:sg_full}
\setlength{\tabcolsep}{1.2pt}
\footnotesize
\begin{tabular*}{\columnwidth}{@{\extracolsep{\fill}}lccccc>{\columncolor{maincol}[2pt][0pt]}c@{}}
\toprule
Policy & Coll.\ (\%) & Off-road (\%) & Kin. & Int. & Map & SG-RMM \\
\midrule
\multicolumn{7}{@{}l}{\emph{Logged initial scenes}} \\
BC & 4.30 & 35.28 & 0.5376 & 0.7630 & 0.6373 & 0.6739 \\
SMART-FR & 3.37 & 34.70 & 0.5377 & 0.7650 & 0.6385 & 0.6753 \\
Log-SMART-FR & 3.27 & 34.60 & \textbf{0.5424} & \textbf{0.7670} & \textbf{0.6393} & \textbf{0.6774} \\
ACF-SMART-FR & 3.85 & 35.56 & 0.5388 & 0.7650 & 0.6375 & 0.6751 \\
\midrule
\multicolumn{7}{@{}l}{\emph{ACF-generated initial scenes}} \\
BC & 5.08 & 35.83 & 0.5250 & 0.7406 & 0.6104 & 0.6519 \\
SMART-FR & 3.45 & 34.97 & 0.5243 & 0.7430 & 0.6112 & 0.6531 \\
Log-SMART-FR & 3.27 & 34.61 & \textbf{0.5294} & 0.7445 & 0.6120 & 0.6551 \\
ACF-SMART-FR & 3.75 & 35.87 & 0.5291 & \textbf{0.7457} & \textbf{0.6127} & \textbf{0.6558} \\
\bottomrule
\end{tabular*}
\par\vspace{2pt}{\scriptsize\raggedright Coll.\ and Off-road: percentages of evaluated agents that experience the event at least once during a rollout.\par}
\end{table}

\subsection{Quantitative Results}
We compare with the published leaderboard entries of the methods in Section~\ref{sec:related_scenario}, where infgen-full-large is an entry of SceneStreamer~\cite{peng2025scenestreamer}. Testing a driving system requires step-by-step simulation because the simulated agents must react to its actions. Among the entries that simulate step by step, ACF-SMART-FR has the highest SG-RMM (0.6546) and the highest kinematic, interactive and map-based scores (Table~\ref{tab:sg_test}). Among the five listed entries, it ranks third in SG-RMM and first on the interactive score. One possible reason for its interactive score is that our agents react to one another at every step, whereas SimFormer~\cite{wang2025simformer} and UniTSG~\cite{xu2025unitsg} generate complete trajectories. They rank higher overall because of better kinematic and map-based scores.

\subsection{Ablation Study}
\label{sec:exp_sg_ablation}
We vary the initialization and the policy separately on \emph{Random8192} (Table~\ref{tab:sg_full}). ACF can place agents in configurations rarely seen in the logs. To isolate the effect of training on these scenes, we compare ACF-SMART-FR with a control, Log-SMART-FR. Both policies start from SMART-FR and use the settings of FR on generated scenes (Section~\ref{sec:impl}), but Log-SMART-FR is fine-tuned on logged initial scenes. We evaluate all policies from logged and ACF-generated initial scenes.

\paragraph*{\textit{Effect of the initial scene}}
SG-RMM varies more between the two initializations than across the four policies. With initialization fixed, SG-RMM varies by less than 1\% across policies. For each policy, switching from logged to ACF-generated initial scenes lowers SG-RMM by about 3\%. The map-based score falls most, by about 4\%, followed by the interactive score by about 3\%. One possible reason is that many vehicles move little during a rollout, so their distances to the road edge and to other agents, which enter these two scores, are largely determined by the initial scene.

\paragraph*{\textit{Effect of policy fine-tuning}}
SMART-FR improves SG-RMM over BC under both initializations and lowers the collision and off-road rates, although it was fine-tuned with RMM on logged scenes only. Its gain thus transfers to SG-RMM and to ACF-generated scenes. The gain from further fine-tuning with SG-RMM depends on the source of the training scenes. Trained on logged scenes, Log-SMART-FR gains 0.0021 over SMART-FR on logged scenes and 0.0020 on ACF-generated scenes. Trained on ACF-generated scenes, ACF-SMART-FR gains 0.0027 on these scenes but does not improve SG-RMM on logged scenes. Training on ACF-generated scenes thus mainly adapts the policy to these scenes, whereas the gain from training on logged scenes carries over to ACF-generated scenes. On ACF-generated scenes, ACF-SMART-FR also has higher collision and off-road rates than SMART-FR. Higher event rates do not necessarily lower SG-RMM, which scores the likelihood of the logged events and not the event rates: the collision likelihood still rises from 0.8831 to 0.8848 and the off-road likelihood from 0.5986 to 0.5992. These SG-RMM gains of 0.0012 to 0.0027 are small relative to the gap of about 0.02 between the two initializations.

\subsection{Qualitative Results}
Fig.~\ref{fig:simulator} compares the log (a) with three rollouts (b)--(d) at a busy intersection. ACF forms plausible queues on two roads entering the intersection, and most vehicles follow the lanes and turn at the intersection. The rollouts in (b) and (c) differ although they start from the same initial scene, and (d) starts from a different one. In this example, our simulator thus generates varied traffic for the same map instead of reproducing the log.

The rollouts also show two types of failure. First, in (c), a vehicle steers around a stopped vehicle ahead in its lane and collides with it. One possible reason is that the fixed vocabulary of motion tokens limits the maneuvers that the vehicle can choose. Second, in (b)--(d), some vehicles drive across areas without lanes (magenta). ACF places them away from the lanes, where vehicles are usually parked. However, the policy sometimes generates motion for them, likely because the map contains no lanes there. Both failures are consistent with the lower interactive and map-based scores with ACF initialization.

\section{Conclusion}
\label{sec:conclusion}

We studied two learning problems in the simulation of interacting agents: joint generation with relative geometry and credit assignment under nonlinear distributional rewards. For the first, ACF couples local geometric predictions through a graph denoiser and jointly updates the physical state of the scene, allowing geometric guidance during sampling. For the second, FR assigns action-wise credit by replacing the acting agent's future statistics and re-evaluating the pool reward. Our analysis of the raw gradient estimate characterizes the bias introduced by this approximation. In traffic simulation, ACF outperforms state-of-the-art scene initializers on nearly all initial-scene metrics and all closed-loop metrics. FR improves the realism of a SMART-based policy on the Waymo \emph{Sim Agents} benchmark, and our simulator obtains the highest SG-RMM among state-of-the-art closed-loop methods on the Waymo \emph{Scenario Generation} benchmark.

This work has limitations. The raw FR gradient estimate can be biased, FR is evaluated only with two realism rewards that score selected features of traffic, and our experiments use one dataset with short scenarios and given maps and agent counts. Transfer to other datasets and the validity of safety estimates obtained with the simulator are untested.

\section*{Acknowledgment}
Claude (Anthropic) was used to draft and edit text in all sections of this manuscript and to write the code that produces its tables and figures. GPT (OpenAI) was used to review and edit the manuscript and to generate the icons of vehicles, cyclists and pedestrians in Figs.~\ref{fig:teaser}--\ref{fig:acf}. The remaining figure content consists of schematics and plots produced by code from the experimental data. The authors checked all content and are responsible for it.

\bibliographystyle{IEEEtran}
\bibliography{references}

\end{document}